\documentclass[letterpaper]{article}
\usepackage[ccby]{aaai2027}
\usepackage[hyphens]{url}
\usepackage{graphicx}
\usepackage{natbib}
\usepackage{caption}
\usepackage{amsmath,amssymb,amsfonts,mathtools,amsthm}
\usepackage{booktabs}
\usepackage{array}

\newtheorem{theorem}{Theorem}[section]
\newtheorem{proposition}[theorem]{Proposition}
\newtheorem{lemma}[theorem]{Lemma}
\newtheorem{corollary}[theorem]{Corollary}
\theoremstyle{definition}
\newtheorem{definition}[theorem]{Definition}
\newtheorem{example}[theorem]{Example}
\newtheorem{remark}[theorem]{Remark}

\newcommand{\N}{\mathbb{N}}
\newcommand{\R}{\mathbb{R}}
\newcommand{\Prob}{\mathsf{P}}
\newcommand{\X}{\mathcal{X}}
\newcommand{\A}{\mathcal{A}}
\newcommand{\B}{\mathcal{B}}
\newcommand{\E}{\mathcal{E}}
\newcommand{\I}{\mathcal{I}}
\newcommand{\Q}{\mathcal{Q}}
\newcommand{\one}{\mathbf{1}}
\newcommand{\RG}{\mathsf{RG}}
\newcommand{\Det}{\mathsf{det}}
\newcommand{\Ran}{\mathsf{ran}}

\newcommand{\eps}{\varepsilon}
\newcommand{\At}{\operatorname{At}}
\newcommand{\val}{\operatorname{val}}

\title{Countable Conflict Hypergraphs Characterize Hidden-Seed Randomized Multiclass Robustness}
\author{Yutong Zhang\textsuperscript{\rm 1}, Yifan Zhu\textsuperscript{\rm 2}, Yaoran Yang\textsuperscript{\rm 1}, Peisong He\textsuperscript{\rm 3}\corresponding}
\affiliations{\textsuperscript{\rm 1}School of Mathematics, Sichuan University, Chengdu, China\\
\textsuperscript{\rm 2}College of Computer Science, Sichuan University, Chengdu, China\\
\textsuperscript{\rm 3}School of Cyber Science and Engineering, Sichuan University, Chengdu, China\\
\{yutongzhang, zyfan, yangyaoran\}@stu.scu.edu.cn, gokeyhps@scu.edu.cn}

\begin{document}
\maketitle
\begin{abstract}
When two classes can produce the same perturbed input, a deterministic classifier must give it one label. A randomized classifier can give both labels a chance if the attacker chooses the input before the draw. We characterize this gain in optimal robust accuracy for finite or countably supported distributions with finitely many classes and nonempty measurable attack sets on a standard Borel feature space. A conflict hypergraph records which groups of distinctly labeled inputs share a perturbation. The deterministic optimum is the maximum weight of examples that can all be protected (integral packing). Allowing fractional guarantees on their probabilities of correct prediction gives the randomized optimum (fractional packing). Measurable classifiers attain both. On any finite subset with its original weights, the difference between these values estimates the population gain to within the omitted mass. This bound is sharp. In a string-deletion task, nine labeled strings suffice to certify a positive gain on an infinite population. For \(K\ge2\) classes the largest possible gain is \(1/2-1/K\), attained even on infinite support. We also give certificates from approximate solutions and check the packing predictions against direct solutions of finite games.
\end{abstract}

\begin{links}
    \link{Code}{https://github.com/anetigone/countable-conflict-hypergraphs}
\end{links}

\section{Introduction}
Consider a server that assigns one of three labels to a string. The string has a protected context \(0^m\), \(m\ge1\), and a payload \(ab\), \(ac\), or \(bc\), whose labels are respectively 1, 2, and 3. The attacker knows the original string and label and may delete at most one payload character. Within a fixed context, a received payload of \(a\) is consistent with classes 1 and 2, \(b\) with 1 and 3, and \(c\) with 2 and 3. Each pair of classes can therefore be confused, but no received string is consistent with all three.

A deterministic classifier can protect at most one of these three classes against every allowed deletion, and it can protect any one of them. Suppose instead that the attacker commits to its input before the server draws the returned label. Let \(z_j\) be a lower bound on the probability of correctly predicting class \(j\) under every allowed deletion. At a shared character, the probabilities of the two possible labels sum to at most one, giving
\[
 z_1+z_2\le1,\qquad z_1+z_3\le1,\qquad z_2+z_3\le1.
\]
Summing gives \(z_1+z_2+z_3\le3/2\). Splitting probability equally between the two labels at each shared character and classifying an intact payload correctly attains \(z_j=1/2\) for every class. With equally likely classes in this context, the optimal deterministic and randomized accuracies are therefore \(1/3\) and \(1/2\), respectively.

Give each of the three strings in context \(m\) mass \(2^{-m}/3\). Deletion preserves context, so the first three contexts contain nine labeled strings of total mass \(7/8\). With their original probabilities, these contribute \(7/16\) and \(7/24\) to optimal randomized and deterministic accuracy, respectively. Our finite certificate shows that even if the remaining conflicts are unknown, these nine atoms certify a population improvement of at least
\[
 (7/16-7/24)-1/8=1/48.
\]
Here the complete model also gives the exact improvement \(1/2-1/3=1/6\). The certificate requires only the observed conflicts and the mass omitted from the calculation.

Adversarial classification studies such prediction problems under prescribed test-time perturbations \citep{biggio2013evasion,szegedy2014intriguing,goodfellow2015explaining,madry2018towards}. A predictor may randomize its label or its choice of model \citep{pinot2019theoretical,pinot2020randomization}. Randomized smoothing instead uses the most likely label under input noise to define a classifier \citep{cohen2019certified}. \citet{feige2018robust} formulate finite multiclass robust inference as a zero-sum game and characterize optimal strategies by fractional independent sets and fractional covers of a hypergraph. Optimal multiclass robust accuracy depends on which differently labeled examples can yield the same perturbed input \citep{gnecco2023role,garcia2023multimarginal,dai2023characterizing}. \citet{dai2023characterizing} describe finite multiclass robust loss through a conflict hypergraph. \citet{heredia2025unveiling} relate finite norm-ball instances to integral and fractional packing and identify infinite discrete distributions as a further question. Optimal transport gives characterizations for broader Borel laws \citep{garcia2023multimarginal,garcia2026existence} and algorithms for finite empirical distributions \citep{garcia2024computing}.

We allow countably many positive-probability input--label pairs (atoms) and arbitrary nonempty measurable attack sets. Optimal packings give measurable classifiers on the whole feature space. Even when omitted and retained atoms conflict, the population gain is positive exactly when the gain on some finite subset, computed with the original weights, exceeds the omitted mass. We also determine the largest possible gain for each class count. With two classes the gain is zero.

\section{Prediction under Adversarial Perturbations}
\subsection{Labeled inputs, attack sets, and accuracy}
Let \((\X,\A)\) be a standard Borel feature space, let \([K]=\{1,\ldots,K\}\) be a finite nonempty label set, and let \(\Prob\) be a probability measure on \((\X\times[K],\A\otimes2^{[K]})\) concentrated on a finite or countable set. Its positive-mass point atoms
\[
 \At(\Prob)=\{(x,y):\Prob(\{(x,y)\})>0\}
\]
carry total mass one by countable additivity. Index these distinct feature--label pairs by \(V=[n]\) or \(V=\N\) and set \(p_i=\Prob(\{(x_i,y_i)\})>0\). Then
\[
 \Prob=\sum_{i\in V}p_i\delta_{(x_i,y_i)},\qquad
 \sum_{i\in V}p_i=1 .
\]
The atoms and weights are determined by the law up to re-enumeration. For each feature occurring among the atoms, the attacker may choose a perturbed input from a nonempty measurable set \(B_i=\B(x_i)\in\A\). The same feature receives the same set even if it occurs with different labels.

A deterministic classifier is a measurable map \(f:\X\to[K]\). A randomized classifier returns label \(c\) on input \(u\) with probability \(q_c(u)\). The resulting stochastic kernel is a measurable map \(q:\X\to\Delta_K\) into the probability simplex. The guaranteed success probabilities at atom \(i\) are
\[
 s_i(f)=\inf_{u\in B_i}\one\{f(u)=y_i\},\qquad
 s_i(q)=\inf_{u\in B_i}q_{y_i}(u).
\]
The attacker chooses separately for each original feature and label. The guarantees are measurable on the support because every subset of its countably many atoms is measurable. Even when an infimum is not attained, averaging these guarantees gives the robust accuracies
\begin{align*}
 A_{\Det}(f)&=\sum_i p_i s_i(f), &A_{\Ran}(q)&=\sum_i p_i s_i(q),\\
 A^*_{\Det}&=\sup_f A_{\Det}(f), &A^*_{\Ran}&=\sup_q A_{\Ran}(q),
\end{align*}
with suprema over all measurable rules of the indicated kind. Each risk is one minus the corresponding accuracy. The population improvement is
\[
 \RG(\Prob;\B)=R^*_{\Det}-R^*_{\Ran}=A^*_{\Ran}-A^*_{\Det}.
\]

\begin{proposition}
\label{prop:nonseparated}
If measurable sets cannot distinguish certain inputs, the gap computed from weighted examples can depend on the representatives. Two representations of the same law can yield gaps of \(0\) and \(1/10\) under a fixed pointwise attack assignment.
\end{proposition}
\begin{proof}
For \(r\in\mathbb Z/5\mathbb Z\), take disjoint measurable blocks \(D_r=\{a_r,b_r\}\) and singletons \(\{w_r\}\) as generators of the sigma-algebra. Then \(\delta_{a_r}=\delta_{b_r}\). Give the five blocks equal mass and labels \((1,2,3,1,2)\). Set \(\B(a_r)=D_r\), \(\B(b_r)=\{w_{r-1},w_r\}\), and \(\B(w_r)=\{w_r\}\). Choosing the \(a_r\) gives five disjoint attack sets. Choosing the \(b_r\) gives conflicts between five cyclically adjacent pairs. A deterministic classifier can protect two nonadjacent vertices, but no three vertices are pairwise nonadjacent. Summing the five pair constraints gives fractional accuracy at most \(1/2\), attained by uniform splitting at each witness. Thus the gaps are \(0\) and \(1/2-2/5=1/10\).
\end{proof}

\subsection{Hidden versus visible random seeds}
In the hidden-seed game the attacker knows atom \(i\) and the entire kernel \(q\), then commits to \(u\in B_i\). The server draws a fresh seed after this commitment. The attacker may use earlier replies to choose its input. Given those replies and the committed input \(u\), the independent final draw still returns a label with distribution \(q(u)\). Thus the infimum of the success probability is \(s_i(q)\). Randomizing the attack point averages probabilities that are all at least this infimum. For any positive tolerance one can choose an attack point within the tolerance separately at each of the countably many atoms.

One realization uses \(T\sim\mathrm{Unif}[0,1]\), cumulative probabilities \(S_c(u)=\sum_{r=1}^c q_r(u)\), and
\[
 F_q(u,T)=\min\{c\in[K]:T\le S_c(u)\}.
\]
The event \(F_q(u,t)\le c\) is \(t\le S_c(u)\), which is jointly measurable in \((u,t)\). Fixing the seed gives a measurable deterministic classifier. The seeds returning \(c\) at \(u\) form an interval of length \(q_c(u)\).

\begin{proposition}
\label{prop:visible}
If the attacker sees the realized deterministic classifier before choosing the perturbation, the optimal visible-seed accuracy is
\[
 \sup_{f_\omega}\mathbb E_\omega A_{\Det}(f_\omega)=A^*_{\Det}.
\]
The supremum ranges over classifiers drawn independently of the data whose robust accuracy is measurable as a function of the draw.
\end{proposition}
\begin{proof}
Every realized accuracy is at most \(A^*_{\Det}\). For any \(\eta>0\), always using a classifier within \(\eta\) of the deterministic optimum gives the reverse inequality as \(\eta\downarrow0\).
\end{proof}
The attacker can compare predictions across perturbations of the same input after seeing the draw. Two implementations with the same label probabilities at every input can therefore have different visible accuracies. The optimal value in Proposition~\ref{prop:visible} takes a supremum over such classifiers.

\subsection{Which attacks give a shared constraint?}
Atoms with distinct labels form a conflict edge when they can all produce the same perturbed input. Specifically, the hypergraph \(H=(V,\E)\) has edges
\[
 \varnothing\ne e\subseteq V,\quad |e|=|\{y_i:i\in e\}|<\infty,
 \quad \bigcap_{i\in e}B_i\ne\varnothing.
\]
There are at most \(K\) vertices per edge and countably many edges. Every singleton is an edge. At a shared input, several atoms with the same label rely on the same prediction probability. Each label therefore appears at most once per edge. If three distinct labels share a point, pair constraints alone would admit \((1/2,1/2,1/2)\), which exceeds the available unit probability there.

\begin{proposition}
\label{prop:maximal}
The maximal edges suffice for the fractional packing constraints. For binary decision variables, the pairwise conflict constraints suffice. To obtain the induced constraints on a finite \(F\subseteq V\) from stored maximal edges, intersect each maximal edge with \(F\) and retain its nonempty intersections.
\end{proposition}
\begin{proof}
Every edge extends to a maximal one in at most \(K-|e|\) strict enlargements. For nonnegative variables its sum cannot exceed that of a containing edge. An integral selection violates an edge constraint precisely when it includes at least two of its vertices. Finally, every nonempty intersection of a maximal edge with \(F\) is an induced edge, and every induced edge is contained in such an intersection.
\end{proof}

\section{Optimal Robust Accuracy from a Conflict Hypergraph}
An integral packing selects atoms to protect. A fractional packing assigns each atom a lower bound on its probability of a correct prediction. The feasible sets are
\begin{align*}
 \I(H)&=\{a\in\{0,1\}^{V}:\textstyle\sum_{i\in e}a_i\le1\ \forall e\in\E\},\\
 \Q(H)&=\{z\in[0,1]^{V}:\textstyle\sum_{i\in e}z_i\le1\ \forall e\in\E\}.
\end{align*}
Weighting each guarantee by the atom's probability gives
\[
 \alpha_p(H)=\sup_{a\in\I(H)}\sum_i p_i a_i,\qquad
 \alpha_p^*(H)=\sup_{z\in\Q(H)}\sum_i p_i z_i .
\]

\begin{lemma}
\label{lem:compact}
Both feasible sets are compact in their product topologies, and the weighted objective is continuous. Both suprema are attained.
\end{lemma}
\begin{proof}
Each edge inequality defines a closed set because the sum over its finitely many coordinates is continuous. The feasible sets are closed subsets of compact products and contain zero. The finite partial objectives are continuous. They converge uniformly to the full objective because their error is bounded by \(\sum_{i>m}p_i\to0\). The objective is therefore continuous on both feasible sets.
\end{proof}

\begin{theorem}
\label{thm:packing}
For every instance defined above, both optimal accuracies are attained by measurable classifiers, and
\begin{align*}
 A^*_{\Det}&=\alpha_p(H),    &R^*_{\Det}&=1-\alpha_p(H),\\
 A^*_{\Ran}&=\alpha_p^*(H), &R^*_{\Ran}&=1-\alpha_p^*(H).
\end{align*}
Consequently, \(\RG(\Prob;\B)=\alpha_p^*(H)-\alpha_p(H)\).
\end{theorem}

\begin{proof}
A deterministic classifier gives a feasible vector \(a_i=s_i(f)\) because it can predict only one of the distinct labels at a shared input. Conversely, fix \(a\in\I(H)\) and put \(U_c=\bigcup_{i:a_i=1,\,y_i=c}B_i\). These countable unions are measurable and pairwise disjoint. A point in two unions would put two selected atoms with different labels in conflict. Label each \(U_c\) by \(c\) and use a fixed default label elsewhere. The resulting classifier protects every selected atom. Maximizing the objective and applying Lemma~\ref{lem:compact} gives the deterministic equality and attainment.

For a measurable kernel, put \(z_i=s_i(q)\). At a witness \(u\) common to any edge, each \(z_i\le q_{y_i}(u)\) and the distinct class probabilities sum to at most one. Thus \(z\in\Q(H)\).

Conversely, take any \(z\in\Q(H)\). At input \(u\), the probability of label \(c\) must cover the guarantee for every class-\(c\) atom whose attack set contains \(u\). The smallest allocation that covers these lower bounds is
\begin{equation}
 g_c(u)=\sup_{i:y_i=c}z_i\one_{B_i}(u),\qquad \sup\varnothing:=0 .
 \label{eq:g}
\end{equation}
Each \(g_c\) is measurable as a countable supremum. Fix \(u\) and \(\eta>0\). For each class with \(g_c(u)>0\), choose an atom of that class covering \(u\) with \(z_i>g_c(u)-\eta/K\). If any such classes exist, the chosen vertices form an edge witnessed by \(u\), hence their demands sum to at most one. It follows that \(\sum_c g_c(u)\le1+\eta\), also true if all demands vanish. Let \(\eta\downarrow0\).

Assign the remaining probability to class one by setting
\[
 q_1^z(u)=g_1(u)+1-\sum_{c=1}^K g_c(u).
\]
For \(c\ge2\), set \(q_c^z(u)=g_c(u)\). These measurable probabilities sum to one and define a kernel. For each atom \(i\), the kernel assigns at least \(z_i\) to its correct label throughout \(B_i\). Applying this construction to a maximizing \(z^*\) gives an optimal classifier, since the packing objective already upper-bounds every kernel's accuracy. The risk identities follow by subtracting the accuracies from one.
\end{proof}

\section{Finite-Prefix Bounds and Class Count}

Suppose we know the attack sets and population weights of a finite set of atoms \(F\subseteq V\). Its induced hypergraph is \(H_F=(F,\{e\in\E:e\subseteq F\})\). Keep the population weights \(p_i\) on \(F\) so success is measured against the whole population. Write
\begin{align*}
 \alpha_F&=\alpha_{p_F}(H_F),
 &\alpha_F^*&=\alpha_{p_F}^*(H_F),\\
 \Delta_F&=\alpha_F^*-\alpha_F,
 &\tau(F)&=\sum_{i\notin F}p_i.
\end{align*}
The choice of \(F\) can depend on the weights, indices, or available attack sets. When only global maximal edges are stored, intersect them with \(F\) as in Proposition~\ref{prop:maximal}.

\begin{theorem}
\label{thm:tail}
For every finite \(F\subseteq V\),
\begin{align}
 0\le\alpha_p(H)-\alpha_F&\le\tau(F),
 &0\le\alpha_p^*(H)-\alpha_F^*&\le\tau(F),
 \nonumber\\
 \left|\RG(\Prob;\B)-\Delta_F\right|&\le\tau(F).
 \label{eq:tail-gap}
\end{align}
If the finite sets \(F_m\) increase to cover \(V\), then \(\Delta_{F_m}\to\RG(\Prob;\B)\). For three or more available classes, the coefficient one in \eqref{eq:tail-gap} cannot be reduced.
\end{theorem}
\begin{proof}
Take a feasible vector on \(F\) and set all coordinates outside \(F\) to zero. Each edge \(e\) then has row sum zero if \(e\cap F=\varnothing\), and at most one otherwise, since \(e\cap F\) is an induced edge. Conversely, restricting either global optimizer to \(F\) removes at most \(\tau(F)\) from its objective. Both differences \(\alpha_p-\alpha_F\) and \(\alpha_p^*-\alpha_F^*\) lie in \([0,\tau(F)]\). Subtracting the first from the second gives \(\RG-\Delta_F\), proving \eqref{eq:tail-gap}. Along an exhaustion \(\tau(F_m)\downarrow0\), so the integral and fractional values each increase to their respective population optima.

Adding atoms can decrease the finite gap. The interval based on exact finite optima and exact tail masses can only narrow. For \(F\subseteq G\), the same restriction and extension argument on \(G\) gives \(|\Delta_G-\Delta_F|\le\sum_{i\in G\setminus F}p_i=\tau(F)-\tau(G)\). Thus the lower endpoint \(\Delta_F-\tau(F)\) cannot fall, and the upper endpoint \(\Delta_F+\tau(F)\) cannot rise.

To attain the bound, take a five-cycle \(C_5\) with vertex weights \(2/11\) and cyclic labels \((1,2,3,1,2)\). Each cycle edge has its own shared attack point. The sixth vertex has label three and weight \(1/11\). Its only allowed perturbation is the shared point of vertices \(4\) and \(5\). For \(F=\{1,\ldots,5\}\), \((\alpha_F,\alpha_F^*)=(4/11,5/11)\). Vertices \(\{1,3,6\}\) can all be protected, giving deterministic accuracy at least \(5/11\). Assigning weight \(1/11\) to each of the five constraints
\[
 \{1,2\},\ \{2,3\},\ \{3,4\},\ \{5,1\},\ \{4,5,6\}
\]
counts each cycle vertex twice and the sixth once, bounding the fractional objective by \(5/11\). Hence \(\RG=0\) and \(|\RG-\Delta_F|=\tau(F)=1/11\). For countably infinite support, replace the sixth atom by distinct atoms with the same label and attack set and weights \(2^{-j}/11\), \(j\ge1\). Equality still holds. Every classifier has the same robust success on all these atoms.
\end{proof}

In the six-atom example, normalizing the weights within \(F\) gives a gap of \(1/10\). Subtracting the original tail mass would falsely certify a positive lower bound of \(1/10-1/11=1/110\) for a population with zero gap. For nonempty \(F\), convert accuracies computed with conditional weights \(p_i/(1-\tau(F))\) back to population units by multiplying by \(1-\tau(F)\) before applying \eqref{eq:tail-gap}.

A near-optimal finite solution also controls population risk. Take a feasible integer solution of value at least \(\alpha_F-\varepsilon\). Label the unions of the selected attack sets as in Theorem~\ref{thm:packing}, using the default label elsewhere. The resulting measurable classifier has population accuracy at least \(\alpha_F-\varepsilon\), hence risk at most \(R^*_{\Det}+\varepsilon+\tau(F)\). For a feasible fractional solution worth at least \(\alpha_F^*-\varepsilon\), set omitted coordinates to zero, apply \eqref{eq:g}, and give the remaining probability to the default class. The resulting kernel has risk at most \(R^*_{\Ran}+\varepsilon+\tau(F)\). Both rules use only the retained attack sets and predict everywhere, including points reachable from omitted atoms. Either solver can stop when its verified upper bound on the optimum is within \(\varepsilon\) of a feasible solution value.

Set \(b_1=0\) and \(b_K=1/2-1/K\) for \(K\ge2\). By Corollary~\ref{cor:half} below,
\begin{align}
 \max\{0,\Delta_F-\tau(F)\}
 &\le\RG(\Prob;\B)\nonumber\\
 &\le\min\{b_K,\Delta_F+\tau(F)\}.
 \label{eq:certificate}
\end{align}
For any increasing sequence of finite sets covering \(V\),
\[
 \RG(\Prob;\B)>0
 \quad\Longleftrightarrow\quad
 \exists m:\Delta_{F_m}>\tau(F_m).
\]
If \(\RG>0\), choose \(m\) with \(\tau(F_m)<\RG/2\). Then \eqref{eq:tail-gap} gives \(\Delta_{F_m}\ge\RG-\tau(F_m)>\tau(F_m)\). In the reverse direction, \(\Delta_{F_m}>\tau(F_m)\) makes the lower bound in \eqref{eq:certificate} positive.

\begin{proposition}
\label{prop:prefix-summary}
Consider the first \(M\) complete components of the geometric \(C_5\) family in Section~\ref{sec:closed-form}. Two populations of canonical atoms can agree on \((H_{F_M},p_{F_M},\tau(F_M))\) and still have gaps differing by \(\tau(F_M)/10\). Any estimator using only this summary has worst-case absolute error at least \(\tau(F_M)/20\) on this pair.
\end{proposition}
\begin{proof}
One extension fills the omitted mass with disjoint \(C_5\) components, whose total gap is \(\tau(F_M)/10\). The other uses isolated atoms of the same weights and labels, so their integral and fractional contributions coincide. Both populations can use the same discrete domain and prefix. Leave the second population's extra tail witnesses unused in the first. The estimate \(T\) has the same distribution in both cases. For the two true gaps \(g_1,g_2\), the sum \(|T-g_1|+|T-g_2|\) is at least \(|g_1-g_2|\). Taking expectations shows that the larger expected error is at least half this difference.
\end{proof}

We can bound the gap before finding the optima. The incidence matrix has entries \((M_F)_{ei}=\one\{i\in e\}\) for \(i\in F\) and edges \(e\subseteq F\), including singletons. The fractional program and its dual, which covers vertex weights by assigning weights to edges, are
\begin{align*}
 \max\ &\{p_F^\top z:z\ge0,\ M_Fz\le\one\},\\
 \min\ &\{\one^\top\lambda:\lambda\ge0,\ M_F^\top\lambda\ge p_F\}.
\end{align*}
Take a feasible packing \(z_F\), feasible dual edge weights \(\lambda_F\), a feasible binary selection \(a_F\), and a verified upper bound \(U_F^{\rm IP}\ge\alpha_F\). Every feasible dual cost bounds the fractional optimum from above (weak duality). Thus \eqref{eq:certificate} gives
\begin{align}
 \RG&\ge\max\{0,p_F^\top z_F-U_F^{\rm IP}-\tau(F)\},
 \label{eq:solver-lower}\\
 \RG&\le\min\{b_K,\one^\top\lambda_F-p_F^\top a_F+\tau(F)\}.
 \label{eq:solver-upper}
\end{align}
A feasible binary selection bounds \(\alpha_F\) from below. Certifying a positive gap by \eqref{eq:solver-lower} requires an upper bound on \(\alpha_F\).

\begin{corollary}
\label{cor:half}
For \(K=1\) the gap is zero. For each fixed \(K\ge2\),
\[
 0\le\RG\le (1-2/K)\min\{\alpha_p^*,1-\alpha_p^*\}
 \le \tfrac12-\tfrac1K.
\]
For each such \(K\), finite and countably infinite examples attain \(1/2-1/K\). Across all finite \(K\), the supremum is \(1/2\).
\end{corollary}
\begin{proof}
With one class every atom is always classified correctly. A single-atom population also has zero gap for any available class count because the constant classifier predicting its label succeeds on its entire attack set. For \(K\ge2\), let \(z\) be an optimal fractional solution. Draw a class \(C\) uniformly and an independent threshold \(T\) uniformly on \([0,1/2]\). Select vertices of class \(C\) with \(z_i>T\), and vertices of each other class with \(z_i>1-T\). Two selected vertices of different classes have values summing to more than one because their thresholds sum to one or both equal \(1-T\ge1/2\). Hence no conflicting pair is selected, as the integer constraints require.

A vertex of value \(t\le1/2\) is selected with probability \(2t/K\). For \(t\ge1/2\) the probability is \(1/K+(1-1/K)(2t-1)\). In either case \(t\) minus the selection probability equals \((1-2/K)\min\{t,1-t\}\). Feasibility bounds the expected selected weight by the optimal integral accuracy. Summing over vertices and using \(\sum_i p_i=1\) gives the stated bound, since the weighted sum of the minima is at most each of \(\alpha_p^*\) and \(1-\alpha_p^*\).

To attain the bound, use the complete-graph example of \citet{heredia2025unveiling}. Give \(K\) vertices equal weight and distinct labels. Each pair shares a separate attack point, and no three attack sets intersect. The conflict graph is complete, so \(\alpha_p=1/K\). Summing the pair constraints gives \(\sum_i z_i\le K/2\), attained at \(z_i=1/2\). For infinite support, give disjoint copy \(j\) mass \(2^{-j}\), \(j\ge1\). Their contributions to each accuracy add, preserving the gap. For three classes the maximum is \(1/6\). As \(K\) grows, these examples approach \(1/2\), which no fixed finite class count can reach.
\end{proof}

\begin{corollary}
\label{cor:binary}
If \(K=2\), then \(\RG(\Prob;\B)=0\).
\end{corollary}
\begin{proof}
This gives the binary result of \citet{gnecco2023role} for unrestricted classifiers. It also follows from the structure of a bipartite graph. All nonsingleton edges join opposite labels. On each finite induced graph the incidence matrix is totally unimodular (all square subdeterminants are \(0,\pm1\)). With the coordinate bounds, this makes every vertex of the fractional feasible region integral \citep{schrijver2003combinatorial}. Thus \(\Delta_F=0\) for every finite \(F\), and Theorem~\ref{thm:tail} gives the countable result.
\end{proof}

\section{Examples and Computational Checks}
\subsection{A countably infinite example with positive gap}
\label{sec:closed-form}
Fix $K\ge3$ and $0<\beta<1$. In component $m$, give five atoms total mass $\rho_m=(1-\beta)\beta^{m-1}$, equally divided, and labels $(1,2,3,1,2)$. Atom $r$ can be attacked at either $w_{m,r-1}$ or $w_{m,r}$, with indices modulo five. The components have disjoint witnesses. Each component is a five-cycle. A deterministic classifier can protect at most two vertices and can attain two. Setting each fractional coordinate to $1/2$ attains the upper bound from summing the five pair inequalities. The component contributions sum to deterministic and randomized accuracies $2/5$ and $1/2$, giving $\RG=1/10$. For the first $M$ complete cycles, $\tau(F_M)=\beta^M$ and $\Delta_{F_M}=(1-\beta^M)/10$.

\subsection{Finite certificates}
\begin{proposition}
\label{prop:rational-repair}
On a nonempty finite set of inputs, suppose the stored witness rows $\mathcal W$ and coordinate bounds give all constraints needed for the fractional program. For a nonnegative rational vector $r$, divide each coordinate by the maximum of $1$, all $r_i$, and the stored row sums $\sum_{i\in w}r_i$. The resulting vector $z$ is feasible. If $p^\top z$ exceeds a certified upper bound on the integer optimum, the gap for this finite problem is positive.
\end{proposition}
\begin{proof}
After division, every coordinate and stored row satisfies its bound. These bounds ensure feasibility by hypothesis (see Proposition~\ref{prop:maximal}). For three equally weighted, distinctly labeled inputs sharing one attack point, pair constraints admit \((1/2,1/2,1/2)\), suggesting fractional accuracy \(1/2\). The triple constraint reduces it to the attainable deterministic accuracy \(1/3\).
\end{proof}

\begin{table}[t]
\centering\small
\begin{tabular}{@{}lrr@{}}
\toprule
Family & Instances & Positive gaps\\
\midrule
Weighted bipartite graphs & 108 & 0\\
Rational weights, 3 or 4 classes & 80 & 26\\
Random multiclass witness sets & 100 & 29\\
Random finite attack sets & 750 & 0\\
Exhaustive, three distinct labels & 343 & 6\\
Exhaustive, labels $(1,1,2,3)$ & 2,401 & 0\\
\bottomrule
\end{tabular}
\caption{Finite tests and positive gap counts. Exact checks used rational packings and covers, integer enumeration, or bipartite flow. The exhaustive tests used equal atom weights and three attack points.}
\label{tab:audit}
\end{table}

The rational-weight tests used 40 three-class and 40 four-class instances, with four vertices per class and integer weights drawn uniformly from 1 through 9. They used 24 and 32 shared witnesses, respectively. For each witness we drew the number of classes uniformly from 2 through \(K\), chose that many classes, and drew one vertex per class. The 750 direct checks allowed 1--3 classes, 1--5 attack points, and 1--7 atoms. For each attack set we drew an inclusion probability between 0.15 and 0.85, then included each point independently at that probability. If the set was empty, we added one uniformly sampled point.

Table~\ref{tab:audit} counts instances with a strictly positive gap. The largest certified lower bound on the gap among the 80 rational-weight instances was $55/108-25/54=5/108$. In the exhaustive tests, direct optimization over classifiers and stochastic kernels agreed with packing for every assignment of nonempty attack sets. Each of the six positive cases had gap $1/6$.

\begin{figure*}[t]
\centering
\begin{minipage}[t]{0.485\textwidth}
\centering\includegraphics[width=\linewidth]{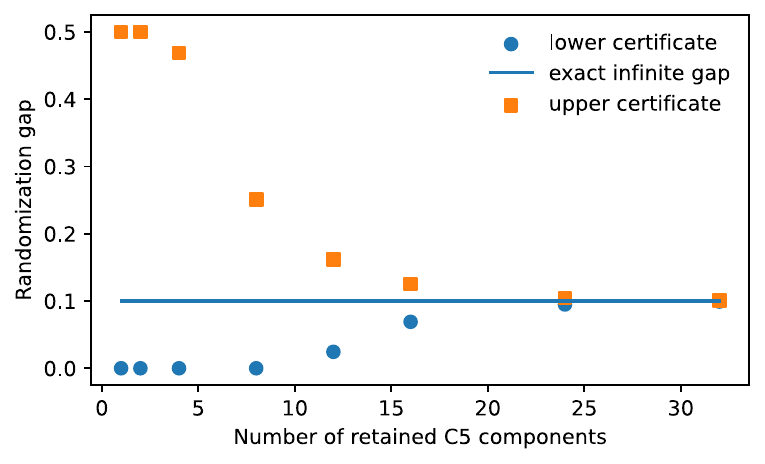}
\captionof{figure}{Certificate endpoints for the sampled prefixes of complete five-cycles at $\beta=0.8$. The upper endpoint uses the class-independent bound $1/2$. The horizontal line marks the exact gap.}\label{fig:certificate}
\end{minipage}\hfill
\begin{minipage}[t]{0.485\textwidth}
\centering\includegraphics[width=\linewidth]{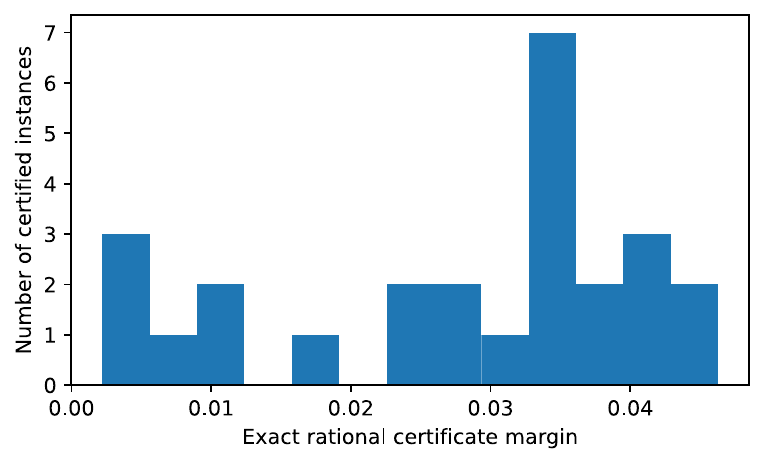}
\captionof{figure}{Distribution of the 26 strictly positive rational margins among 80 generated instances.}\label{fig:exact-margins}
\end{minipage}
\end{figure*}

Figure~\ref{fig:certificate} shows how the bounds tighten as more complete five-cycles are retained. Figure~\ref{fig:exact-margins} shows the distribution of positive gaps in the rationally weighted instances.

\paragraph{The full Wine dataset and a five-row subset.}
On all 178 Wine observations \citep{wine1991}, we min--max scaled each of the 13 features and used closed $\ell_\infty$ attack balls of radius $1/5$ in $\mathbb R^{13}$. An integer packing gives accuracy $119/178$, and a dual cover bounds fractional accuracy by the same value. Searching the full-data conflicts for an induced five-cycle gave rows $(27,74,38,101,141)$ in zero-based scikit-learn order. Conditional on these five rows with equal weights, the gap is $1/10$. The five cycle edges have distances at most \(505/1402\). Among nonadjacent pairs with different labels, the smallest distance is \(107/237\). Axis-aligned boxes intersect precisely when their coordinate intervals intersect in every coordinate. Pairwise intersection of intervals implies a common intersection, so the five pair distances and the different-label chords determine every constraint for these rows. The gap remains $1/10$ when each row is spread uniformly over a maximum-norm cube of radius $0.003$. Cycle-edge midpoints remain reachable from both clouds, and expanded attack regions for differently labeled nonneighbors remain disjoint.

\section{Estimating and Implementing Robust Classifiers}
\subsection{Learning from labeled observations}
Suppose we draw \(n\) labeled examples independently from the same discrete distribution \(P\) and know the attack sets of the observed inputs, including which groups have a common point. If the pair \((x_i,y_i)\) occurs \(N_i\) times, its weight in the empirical distribution \(\widehat P_n\) is \(N_i/n\). The construction in Theorem~\ref{thm:packing} turns each empirical solution into a classifier that can predict on any input. For any fixed classifier, success on each labeled input is between zero and one. Its empirical and population robust accuracies therefore differ by at most the total variation distance \(d_n=\|P-\widehat P_n\|_{\rm TV}\). Optimizing over classifiers preserves this bound for both prediction rules. A classifier that maximizes empirical accuracy comes within \(2d_n\) of the best population accuracy in its class. The estimated gain from randomization is also within \(2d_n\) of its population value. With probability at least \(1-\delta\), Theorem~2.1 of \citet{cohen2020learning} bounds \(d_n\) by
\[
 n^{-1}\sum_{i:N_i>0}\sqrt{N_i}
 +3\sqrt{\log(2/\delta)/(2n)}.
\]
For any fixed finite set of labeled inputs, their sample frequencies converge almost surely to their population weights. Outside that set, the sum of the absolute weight errors is at most the empirical plus the true probability of drawing an omitted input. Taking sets with arbitrarily small omitted probability gives almost-sure convergence of \(d_n\) to zero. The bound computed from the counts also tends to zero for fixed \(\delta\). On \(m\) retained atoms, Cauchy--Schwarz bounds the count term by \(\sqrt{m/n}\). On all remaining atoms it is at most their empirical mass because \(\sqrt{k}\le k\) for every nonnegative integer count. For a held-out estimate, choose a set \(F\) of \(m\) labeled inputs before drawing an independent validation sample. Weight each input in \(F\) by its count divided by the full validation size \(n\) and compute the resulting gap \(\widehat\Delta_F\). If \(\widehat\tau\) is the fraction of validation examples outside \(F\), the population gap differs from \(\widehat\Delta_F\) by at most
\[
 \widehat\tau+\sqrt{2\big((m+1)\log2+\log(1/\delta)\big)/n}
\]
with probability at least \(1-\delta\). To bound the effect of replacing validation frequencies by population weights, let \(d_i=p_i-\widehat p_i\) on \(F\). Each input contributes a success probability in \([0,1]\), so the change in either optimum lies between the sum of the negative \(d_i\) and the sum of the positive ones. The change in the difference of the optima is at most the width of this interval, \(\sum_{i\in F}|d_i|\). By Theorem~\ref{thm:tail}, adding the true omitted mass bounds the error for the population gap. Bounding that mass by \(\widehat\tau+|\tau-\widehat\tau|\) leaves \(\widehat\tau\) plus the sum of the absolute frequency errors for \(m+1\) categories, one for each retained input and one for all omitted inputs. This sum is the maximum signed error over \(2^{m+1}\) choices of signs. For each choice, the signed error is the difference between the mean of a variable in \([-1,1]\) and its sample mean. Hoeffding's inequality and a union bound give the displayed radius. Choosing the prefix on a separate training sample permits the same argument conditional on that prefix.

\subsection{Neural classifiers and changes in the input features}
For finitely many nonempty compact attack sets in a metric feature space, Lipschitz class probabilities suffice for optimal randomized accuracy. Enlarging each set by a small common radius \(h\) preserves which distinct-label groups intersect. Otherwise, some group with empty intersection would have points approaching all its sets. Compactness would give a limit point they share. Replace each indicator in the classifier construction by \((1-d(u,B_i)/h)_+\). This score equals one on \(B_i\), and the classes scoring above zero still correspond to one true conflict edge. With an optimal binary solution, the selected inputs get correct-label probability one, so predicting the highest-scoring class attains the deterministic optimum. For bounded closed axis-aligned boxes in \(\mathbb R^d\), the \(\ell^\infty\) distance to a box is the maximum of zero and finitely many affine functions. A ReLU network can therefore compute the class probabilities \(q\) exactly with an affine output layer. To use softmax, mix \(q\) with a fraction \(0<\eta<1\) of the uniform distribution. Approximate the logarithm on \([\eta/K,1]\) uniformly by a piecewise-linear ReLU function, and apply softmax to the approximate log probabilities. As the approximation error and \(\eta\) tend to zero, the randomized accuracy approaches the same optimum. Exact attainment can fail even on one labeled input, since finite logits give every class positive probability. On countable support, using a finite subset costs at most its omitted probability mass in accuracy, plus any softmax approximation error.

Suppose the attacker may move an input anywhere within distance \(r\) in the feature domain. Pair the original and displaced observations with the same labels and feature displacement at most \(h\le r\) almost surely. Then \(B_{r-h}(X)\subseteq B_r(X')\subseteq B_{r+h}(X)\). A larger ball gives the attacker more choices. Averaging worst-case success and optimizing each classifier type places the displaced population's optimal accuracy at \(r\) between the original optima at \(r+h\) and \(r-h\). Conversely, solving a discrete approximation at these two radii bounds the original accuracies. The randomized lower bound minus the deterministic upper bound gives a lower bound on the gain. As displacement tends to zero, both accuracies converge to their original values if both radius curves are continuous at \(r\). Closed balls show why continuity matters. Two equally likely points at \(-1\) and \(1\) with different labels have optimal accuracy \(1/2\) at radius one. Moving them outward by any positive amount makes both accuracies one. For general distributions, averaging requires measurable worst-case success under the completed distributions. On a Polish space with Borel scores, the inputs admitting a perturbation that scores below a fixed threshold form a projection of a Borel set and hence a universally measurable event.

\section{Discussion}

In the finite corruption game of \citet[Theorem~3]{feige2018robust}, a fractional packing gives optimal accuracy and a fractional cover bounds it from above. Their predictor takes the largest packing coordinate over compatible inputs of each label. \citet[Theorem~1 and Corollary~1]{dai2023characterizing} describe the per-example success probabilities that a classifier can guarantee simultaneously on finite data. For finite norm-ball attacks, \citet[Corollary~3.1]{heredia2025unveiling} express the gain as the difference between fractional and integer optima. Their five-cycle example has gap \(1/10\). Disjoint copies with summable weights give the same gap on infinite support and an exact value for each complete-cycle prefix.

With countably many inputs, the guarantees for compatible examples of one class may have no maximum. Their supremum still gives a measurable class score and an optimal classifier when the guarantees come from an optimal packing. Different finite subsets can yield different predictions at the same input even as their optimal accuracies converge. The classifier built from a finite solution predicts everywhere. For a target excess risk \(\rho>\tau(F)\), a certified solver error of at most \(\rho-\tau(F)\) suffices by Theorem~\ref{thm:tail} and the construction following it.

\subsection{What a finite certificate requires}
For known population weights, the reported precision depends on how tightly each optimization problem was solved and how much probability lies outside the chosen subset. Before clipping the interval to the theoretical range, its width is
\[
 \bigl(\one^\top\lambda_F-p_F^\top z_F\bigr)
 +\bigl(U_F^{\rm IP}-p_F^\top a_F\bigr)
 +2\widehat\tau(F),
\]
where \(\widehat\tau(F)\) is an upper bound on omitted mass. A large first term calls for tighter fractional bounds. If the second term dominates, improve the best feasible binary solution or tighten its certified upper bound. To check a small gain, verify both feasibility and the integer upper bound, then round the lower endpoint down and the upper endpoint up. A strictly positive lower endpoint certifies a gain even after this rounding.

For the string-deletion example, counts alone give the empirical optimum for each classifier type. If \(N_{mc}\) is the count of class \(c\) in context \(m\), the deterministic contribution is the largest class count divided by the sample size. The fractional program either protects that class or splits probability equally, so its contribution is the larger of this count and half the context total, divided by the same sample size. We used this count formula to evaluate the confidence bound on 800 samples with geometric context weights. At decay factors \(0.5\) and \(0.9\), every confidence interval contained the true gain \(1/6\). At sample size \(100{,}000\), the mean absolute errors were \(0.00366\) and \(0.00946\), respectively, over 100 trials per decay factor. A slower decay spreads the same population weight across more sparsely observed contexts.

The binary program needs only pairwise conflicts and coordinate bounds. For the fractional program, stored conflict edges must cover every true edge, with coordinate bounds sufficient for singletons. For closed balls of radius \(r\) in a fixed norm on a Borel domain \(\X\subseteq\R^d\), a nonempty finite set \(e\) of distinctly labeled inputs forms an edge exactly when some \(u\in\X\) satisfies \(\|u-x_i\|\le r\) for every \(i\in e\). Counting intersections outside the domain can add false constraints. Omitting a three-way intersection can certify a false gain.

When population weights are unknown, use the sample counts and the total variation bound of \citet[Theorem~2.1]{cohen2020learning}, or estimate the retained weights and omitted mass on an independent validation sample for a previously chosen subset. Both methods require the attack intersections among the examples used in the optimization.

For a growing sequence of finite subsets, the networks that attain or approach optimal accuracy may grow as well. Beyond discrete populations, using a supremum over compatible inputs requires measurability assumptions. Optimal transport gives results for geometric cost models \citep{garcia2023multimarginal,garcia2026existence}. In the one-query game, the attacker chooses a perturbation before the classifier draws its label. Revealing the seed first gives the attacker a deterministic classifier. If a seed is reused across queries, the per-input probabilities alone do not determine what one prediction reveals about the next.

\section*{Acknowledgments}
Generative AI (ChatGPT, OpenAI) was used to check mathematical arguments, edit the language, and assist in writing code.
\bibliography{references}

@inproceedings{biggio2013evasion,
  author    = {Biggio, Battista and Corona, Igino and Maiorca, Davide and Nelson, Blaine and {\v S}rndi{\'c}, Nedim and Laskov, Pavel and Giacinto, Giorgio and Roli, Fabio},
  title     = {Evasion Attacks against Machine Learning at Test Time},
  booktitle = {Machine Learning and Knowledge Discovery in Databases},
  pages     = {387--402},
  year      = {2013},
  publisher = {Springer}
}

@inproceedings{szegedy2014intriguing,
  author    = {Szegedy, Christian and Zaremba, Wojciech and Sutskever, Ilya and Bruna, Joan and Erhan, Dumitru and Goodfellow, Ian and Fergus, Rob},
  title     = {Intriguing Properties of Neural Networks},
  booktitle = {International Conference on Learning Representations},
  year      = {2014}
}

@inproceedings{goodfellow2015explaining,
  author    = {Goodfellow, Ian J. and Shlens, Jonathon and Szegedy, Christian},
  title     = {Explaining and Harnessing Adversarial Examples},
  booktitle = {International Conference on Learning Representations},
  year      = {2015}
}

@inproceedings{madry2018towards,
  author    = {Madry, Aleksander and Makelov, Aleksandar and Schmidt, Ludwig and Tsipras, Dimitris and Vladu, Adrian},
  title     = {Towards Deep Learning Models Resistant to Adversarial Attacks},
  booktitle = {International Conference on Learning Representations},
  year      = {2018}
}

@inproceedings{cohen2019certified,
  author    = {Cohen, Jeremy M. and Rosenfeld, Elan and Kolter, J. Zico},
  title     = {Certified Adversarial Robustness via Randomized Smoothing},
  booktitle = {Proceedings of the 36th International Conference on Machine Learning},
  series    = {Proceedings of Machine Learning Research},
  volume    = {97},
  pages     = {1310--1320},
  year      = {2019}
}

@inproceedings{pinot2019theoretical,
  author    = {Pinot, Rafael and Meunier, Laurent and Araujo, Alexandre and Kashima, Hisashi and Yger, Florian and Gouy-Pailler, C{\'e}dric and Atif, Jamal},
  title     = {Theoretical Evidence for Adversarial Robustness through Randomization},
  booktitle = {Advances in Neural Information Processing Systems},
  volume    = {32},
  year      = {2019}
}

@inproceedings{pinot2020randomization,
  author    = {Pinot, Rafael and Ettedgui, Rapha{\"e}l and Rizk, Geovani and Chevaleyre, Yann and Atif, Jamal},
  title     = {Randomization Matters: How to Defend against Strong Adversarial Attacks},
  booktitle = {Proceedings of the 37th International Conference on Machine Learning},
  series    = {Proceedings of Machine Learning Research},
  volume    = {119},
  pages     = {7717--7727},
  year      = {2020}
}

@inproceedings{gnecco2023role,
  author    = {Gnecco Heredia, Lucas and Pydi, Muni Sreenivas and Meunier, Laurent and Negrevergne, Benjamin and Chevaleyre, Yann},
  title     = {On the Role of Randomization in Adversarially Robust Classification},
  booktitle = {Advances in Neural Information Processing Systems},
  volume    = {36},
  year      = {2023}
}

@article{garcia2023multimarginal,
  author  = {Garc{\'i}a Trillos, Nicol{\'a}s and Jacobs, Matt and Kim, Jakwang},
  title   = {The Multimarginal Optimal Transport Formulation of Adversarial Multiclass Classification},
  journal = {Journal of Machine Learning Research},
  volume  = {24},
  number  = {45},
  pages   = {1--56},
  year    = {2023}
}

@inproceedings{dai2023characterizing,
  author    = {Dai, Sihui and Ding, Wenxin and Bhagoji, Arjun Nitin and Cullina, Daniel and Zhao, Ben Y. and Zheng, Haitao and Mittal, Prateek},
  title     = {Characterizing the Optimal 0--1 Loss for Multi-class Classification with a Test-time Attacker},
  booktitle = {Advances in Neural Information Processing Systems},
  volume    = {36},
  year      = {2023}
}

@article{garcia2024computing,
  author  = {Garc{\'i}a Trillos, Nicol{\'a}s and Jacobs, Matt and Kim, Jakwang and Werenski, Matthew},
  title   = {An Optimal Transport Approach for Computing Adversarial Training Lower Bounds in Multiclass Classification},
  journal = {Journal of Machine Learning Research},
  volume  = {25},
  number  = {393},
  pages   = {1--45},
  year    = {2024}
}

@article{garcia2026existence,
  author  = {Garc{\'i}a Trillos, Nicol{\'a}s and Jacobs, Matt and Kim, Jakwang},
  title   = {On the Existence of Solutions to Adversarial Training in Multiclass Classification},
  journal = {European Journal of Applied Mathematics},
  volume  = {37},
  number  = {1},
  pages   = {3--23},
  year    = {2026},
  doi     = {10.1017/S0956792524000822}
}

@inproceedings{heredia2025unveiling,
  author    = {Heredia, Lucas Gnecco and Sammut, Matteo and Pydi, Muni Sreenivas and Pinot, Rafael and Negrevergne, Benjamin and Chevaleyre, Yann},
  title     = {Unveiling the Role of Randomization in Multiclass Adversarial Classification: Insights from Graph Theory},
  booktitle = {Proceedings of the 28th International Conference on Artificial Intelligence and Statistics},
  series    = {Proceedings of Machine Learning Research},
  volume    = {258},
  pages     = {3682--3690},
  year      = {2025}
}

@book{schrijver2003combinatorial,
  author    = {Schrijver, Alexander},
  title     = {Combinatorial Optimization: Polyhedra and Efficiency},
  publisher = {Springer},
  year      = {2003}
}

@book{anderson1987linear,
  author    = {Anderson, Edward J. and Nash, Peter},
  title     = {Linear Programming in Infinite-Dimensional Spaces:
               Theory and Applications},
  series    = {Wiley-Interscience Series in Discrete Mathematics
               and Optimization},
  publisher = {Wiley},
  year      = {1987}
}

@book{bogachev2007measure,
  author    = {Bogachev, Vladimir I.},
  title     = {Measure Theory},
  volume    = {1--2},
  publisher = {Springer},
  year      = {2007}
}

@inproceedings{feige2018robust,
  author    = {Feige, Uriel and Mansour, Yishay and Schapire, Robert E.},
  title     = {Robust Inference for Multiclass Classification},
  booktitle = {Proceedings of Algorithmic Learning Theory},
  series    = {Proceedings of Machine Learning Research},
  volume    = {83},
  pages     = {368--386},
  publisher = {PMLR},
  year      = {2018},
  url       = {https://proceedings.mlr.press/v83/feige18a.html}
}

@inproceedings{cohen2020learning,
  author    = {Cohen, Doron and Kontorovich, Aryeh and Wolfer, Geoffrey},
  title     = {Learning Discrete Distributions with Infinite Support},
  booktitle = {Advances in Neural Information Processing Systems},
  volume    = {33},
  year      = {2020},
  url       = {https://papers.nips.cc/paper/2020/hash/291dbc18539ba7e19b8abb7d85aa204e-Abstract.html}
}

@misc{wine1991,
  author    = {Aeberhard, Stefan and Forina, M.},
  title     = {Wine},
  publisher = {UCI Machine Learning Repository},
  year      = {1992},
  doi       = {10.24432/C5PC7J},
  howpublished = {UCI Machine Learning Repository},
  url       = {https://archive.ics.uci.edu/dataset/109/wine}
}

% End of the proceedings paper. The following pages belong to the extended version.
\clearpage
\appendix
\section{Atomic Laws and Attack Sets}
\label{ap:sec:canonical}
\subsection{Positive-mass point atoms}
Let \(K\ge1\) be an integer and write \([K]=\{1,\dots,K\}\). A labeled observation lies in \(\X\times[K]\), with product sigma-algebra \(\A\otimes2^{[K]}\). The feature space \((\X,\A)\) is standard Borel, so each singleton in \(\X\) is measurable \citep{bogachev2007measure}.

\begin{definition}
A probability measure \(\Prob\) on \(\X\times[K]\) is finite or countably atomic if there is a finite or countable set \(C\subseteq\X\times[K]\) with \(\Prob(C)=1\). Write \(\At(\Prob)\) for the set of labeled observations with positive probability,
\[
 \At(\Prob)=\{(x,y)\in\X\times[K]:\Prob(\{(x,y)\})>0\}.
\]
\end{definition}

\begin{proposition}
\label{ap:prop:canonical}
If \(\Prob\) is finite or countably atomic, then \(\At(\Prob)\) is finite or countable and \(\Prob(\At(\Prob))=1\). For any enumeration \(((x_i,y_i))_{i\in V}\) of \(\At(\Prob)\), with \(V=[n]=\{1,\ldots,n\}\) or \(V=\N\),
\begin{align}
 \Prob&=\sum_{i\in V}p_i\delta_{(x_i,y_i)},
 \label{ap:eq:canonical-expansion}\\
 p_i&=\Prob(\{(x_i,y_i)\})>0,
 &\sum_{i\in V}p_i&=1.
 \label{ap:eq:canonical-weights}
\end{align}
In any positive-weight Dirac expansion of \(\Prob\), adding the weights of repeated points gives exactly the points and weights in \eqref{ap:eq:canonical-expansion}, up to their order.
\end{proposition}

\begin{proof}
Choose countable \(C\) with \(\Prob(C)=1\). Countable additivity gives
\[
 1=\Prob(C)=\sum_{z\in C}\Prob(\{z\}).
\]
The points of \(C\) with positive probability therefore carry total mass one. Every point outside \(C\) has probability zero, so these positive-mass points are exactly \(\At(\Prob)\). In another representation \(\sum_jr_j\delta_{z_j}\), evaluate both sides on the measurable singleton \(\{z\}\). The total weight of the terms at \(z\) must equal \(\Prob(\{z\})\), which determines the merged representation up to order.
\end{proof}

For each feature value \(x_i\) that occurs with positive probability, the attack assignment gives the set of inputs the attacker may choose,
\begin{equation}
 B_i=\B(x_i)\in\A,
 \qquad B_i\ne\varnothing.
 \label{ap:eq:attack-assignment}
\end{equation}
Two distinct atoms can share a feature value \(x\) when their labels differ. Since \(\B\) depends only on \(x\), both atoms have the same attack set.

\begin{proposition}
\label{ap:prop:enumeration}
Renumbering the atoms preserves all population risks and packing values. It also preserves the values for a finite subset \(F\) when we use the new indices of the same atoms. Taking the first \(m\) indices afresh can select a different subset.
\end{proposition}

\begin{proof}
Renumber each vertex together with its weight, label, attack set, and packing coordinate. This preserves every edge constraint and every term in the robust accuracy and packing objectives, for integral and fractional solutions alike. The same argument applies to a fixed subset \(F\). A new ordering can change which atoms appear first, but along any increasing sequence of finite subsets that covers all atoms, the omitted mass tends to zero.
\end{proof}

\subsection{Indistinguishable feature values}
Two feature values can give the same Dirac measure even when the attack assignment gives them different sets of perturbations. In that case the gap computed from a list of atoms can depend on which list represents the law.

\begin{example}
\label{ap:ex:nonseparated}
Let \(r\in\mathbb{Z}/5\mathbb{Z}\), and set
\[
 \X=\{a_r,b_r,w_r:r=0,\ldots,4\}.
\]
Let \(D_r=\{a_r,b_r\}\), and let \(\A\) be the sigma-algebra generated by
\[
 D_0,\ldots,D_4,\{w_0\},\ldots,\{w_4\}.
\]
No measurable set separates \(a_r\) from \(b_r\), hence \(\delta_{a_r}=\delta_{b_r}\). Let
\[
 (y_0,y_1,y_2,y_3,y_4)=(1,2,3,1,2)
\]
and define a fixed attack assignment on \(\X\) by
\begin{align*}
 \B(a_r)&=D_r,
 &\B(b_r)&=\{w_{r-1},w_r\},\\
 \B(w_r)&=\{w_r\}.
\end{align*}
In this example, take all witness indices modulo five. Every displayed attack set is measurable and nonempty. Define
\[
 \Prob=\frac15\sum_{r=0}^4\delta_{(a_r,y_r)}.
\]
Because \(\delta_{a_r}=\delta_{b_r}\), the same probability measure also satisfies
\[
 \Prob=\frac15\sum_{r=0}^4\delta_{(b_r,y_r)}.
\]
Using the first expansion, the five attack sets \(D_r\) are pairwise disjoint, so the conflict hypergraph has only singleton edges and
\[
 \alpha_p=\alpha_p^*=1,
 \qquad \RG=0.
\]
In the second expansion, each attack set \(\{w_{r-1},w_r\}\) intersects only its two neighbors around the cycle. Neighbors have different labels, so the pair conflicts form \(C_5\). Hence
\[
 \alpha_p=\frac25,
 \qquad \alpha_p^*=\frac12,
 \qquad \RG=\frac1{10}.
\]
The two lists represent the same probability measure and use the same pointwise attack assignment. Choosing a different representative for each atom changes the resulting gap from \(0\) to \(1/10\).
\end{example}

\begin{remark}
On an arbitrary measurable feature space one may instead specify an indexed family
\[
 \mathfrak D=((p_i,x_i,y_i,B_i))_{i\in V},
\]
where the positive weights sum to one and every attack set is measurable and nonempty. Given this list, the packing and classifier constructions and the tail bounds apply directly, giving \(R^*(\mathfrak D)\) and \(\RG(\mathfrak D)\). To define risk from the measure instead, one can group \(x,x'\) into a single equivalence class whenever \(\delta_x=\delta_{x'}\). The decision rules and attack sets must then be well defined and measurable on the quotient space. Using the singleton-mass definition also requires measurable singletons on that space. A sigma-algebra can distinguish every pair of points without containing every singleton.
\end{remark}

\section{Operational Meaning of Randomization}
\label{ap:sec:timing}

\subsection{Deterministic and hidden-seed risks}
A deterministic classifier is a measurable map \(f:\X\to[K]\). A stochastic classifier is a measurable map
\[
 q:\X\to\Delta_K,
 \qquad
 \Delta_K=\left\{r\in[0,1]^K:\sum_{c=1}^K r_c=1\right\}.
\]
For atom \(i\), define the worst-case probability of predicting its label correctly,
\begin{align}
 s_i(f)&=\inf_{u\in B_i}\one\{f(u)=y_i\}\in\{0,1\},
 \label{ap:eq:det-success}\\
 s_i(q)&=\inf_{u\in B_i}q_{y_i}(u)\in[0,1].
 \label{ap:eq:ran-success}
\end{align}
Averaging these success probabilities using the atom weights gives the robust accuracies and risks
\begin{align}
 A_{\Det}(f;\Prob,\B)&=\sum_{i\in V}p_i s_i(f),
 \label{ap:eq:det-accuracy}\\
 R_{\Det}(f;\Prob,\B)&=1-A_{\Det}(f;\Prob,\B),
 \label{ap:eq:det-risk}\\
 A_{\Ran}(q;\Prob,\B)&=\sum_{i\in V}p_i s_i(q),
 \label{ap:eq:ran-accuracy}\\
 R_{\Ran}(q;\Prob,\B)&=1-A_{\Ran}(q;\Prob,\B).
 \label{ap:eq:ran-risk}
\end{align}
where each accuracy sum converges absolutely because its \(i\)th term lies in \([0,p_i]\). Optimizing over all measurable classifiers of each type gives
\begin{align}
 A^*_{\Det}(\Prob;\B)&=\sup_f A_{\Det}(f;\Prob,\B),
 \label{ap:eq:det-opt-accuracy}\\
 R^*_{\Det}(\Prob;\B)&=1-A^*_{\Det}(\Prob;\B),
 \label{ap:eq:det-opt}\\
 A^*_{\Ran}(\Prob;\B)&=\sup_q A_{\Ran}(q;\Prob,\B),
 \label{ap:eq:ran-opt-accuracy}\\
 R^*_{\Ran}(\Prob;\B)&=1-A^*_{\Ran}(\Prob;\B),
 \label{ap:eq:ran-opt}\\
 \RG(\Prob;\B)&=R^*_{\Det}(\Prob;\B)-R^*_{\Ran}(\Prob;\B).
 \label{ap:eq:rg-def}
\end{align}
In \eqref{ap:eq:det-success}--\eqref{ap:eq:ran-success}, the attacker can use both the feature and its true label to choose a perturbation. We take the worst success probability for each labeled atom, then average over the population.

\subsection{Every kernel is a hidden-seed classifier}
\begin{lemma}
\label{ap:lem:seed-realization}
For every measurable \(q:\X\to\Delta_K\), there is a jointly measurable map
\[
 F_q:\X\times[0,1]\to[K]
\]
such that for a uniform random variable \(T\) on \([0,1]\),
\[
 \Pr(F_q(u,T)=c)=q_c(u)
 \qquad(u\in\X,\ c\in[K]).
\]
For every fixed \(t\), the map \(u\mapsto F_q(u,t)\) is a measurable deterministic classifier.
\end{lemma}

\begin{proof}
Let \(S_c(u)=\sum_{r=1}^c q_r(u)\), with \(S_0=0\). Use these cumulative probabilities to assign a label to each draw of the seed,
\[
 F_q(u,t)=\min\{c:t\le S_c(u)\},
 \qquad t\in[0,1].
\]
Since \(S_K(u)=1\), every seed value selects a label. For joint measurability, use the threshold identity
\[
 \{(u,t):F_q(u,t)\le c\}=\{(u,t):t\le S_c(u)\}
\]
whose right-hand side is measurable in \((u,t)\) because \(S_c\) is measurable. At a fixed input, the interval of seeds that selects label \(c\) has length \(S_c(u)-S_{c-1}(u)=q_c(u)\). At a fixed seed, the same threshold test is measurable in \(u\).
\end{proof}

Suppose the attacker observes atom \(i\) and the kernel \(q\) and chooses \(u\in B_i\). The classifier then draws an independent hidden seed \(T\). At the input the attacker chose, the probability of a correct prediction is
\[
 \mathbb E_T\one\{F_q(u,T)=y_i\}=q_{y_i}(u).
\]
Taking the infimum over \(u\in B_i\) gives \(s_i(q)\). For any \(\eta>0\), choose one perturbation for each of the countably many atoms so that its success probability is at most \(s_i(q)+\eta\). Averaging with weights that sum to one gives accuracy within \(\eta\) of the worst-case value, even if some infima are never attained.

\subsection{Visible-seed collapse}
\begin{proposition}
\label{ap:prop:visible}
On a probability space \((\Omega,\mathcal F,\mu)\), let the seed \(\omega\) select a measurable deterministic classifier \(f_\omega:\X\to[K]\). Assume that its robust accuracy \(\omega\mapsto A_{\Det}(f_\omega;\Prob,\B)\) is measurable. If the attacker observes the selected classifier before choosing a perturbation, then
\[
 \sup_{(\Omega,\mu,f_\omega)}
 \mathbb E_\omega A_{\Det}(f_\omega;\Prob,\B)
 =A^*_{\Det}(\Prob;\B).
\]
Consequently the visible-seed randomization gap is zero for every instance.
\end{proposition}

\begin{proof}
For every \(\omega\),
\[
 A_{\Det}(f_\omega;\Prob,\B)\le A^*_{\Det}(\Prob;\B).
\]
Averaging over seeds gives the upper bound. For the reverse inequality, draw a single deterministic classifier with probability one, choosing one whose accuracy is at least \(A^*_{\Det}-\eta\). This works for every \(\eta>0\), so let \(\eta\downarrow0\). The packing theorem below also gives a deterministic classifier attaining the optimum.
\end{proof}

Let the perturbations \(u\) form a nonempty set. For each fixed \(u\), assume the success variable \(X_{\cdot,u}\) is measurable in the seed, with a common bound on its absolute value for all \(u\). Also assume \(\omega\mapsto\inf_u X_{\omega,u}\) is measurable. For every choice of \(u\), we have \(\inf_v X_{\omega,v}\le X_{\omega,u}\). Taking expectations and then taking the infimum of the right side over \(u\) gives
\[
 \mathbb E_\omega\inf_u X_{\omega,u}
 \ \le\ \inf_u\mathbb E_\omega X_{\omega,u}.
\]
The pointwise infimum need not be measurable even when each fixed action has measurable success. Take the Lebesgue probability space on \([0,1]\) and let the choices \(u\) range over a non-Lebesgue-measurable subset \(D\). For each \(u\), \(X_{\omega,u}=\one\{\omega\ne u\}\) is measurable in \(\omega\), but the infimum is the nonmeasurable indicator \(\one\{\omega\notin D\}\).

\begin{example}
\label{ap:ex:fixed-kernel}
In a uniform five-cycle, write \(w_r\) for the witness shared by adjacent atoms \(r,r+1\), with indices modulo five and labels as in Section~\ref{ap:sec:examples}. Consider the kernel that gives each of those two labels probability \(1/2\) at \(w_r\). Its hidden-seed accuracy is \(1/2\). To describe which predictions a common seed makes at the five witnesses, let \(b_r=0\) mean that \(w_r\) predicts \(y_r\) and \(b_r=1\) that it predicts \(y_{r+1}\). Atom \(r\) is robustly correct precisely when \((b_{r-1},b_r)=(1,0)\).

First set all five bits equal to one fair coin flip. Each witness then has the prescribed label probabilities, but no atom has the required \(1\)-to-\(0\) transition. The visible-seed accuracy is zero. Now draw the bit string \(10100\) or its complement with equal probability. Again each bit is fair, while each string has two cyclic transitions from 1 to 0. The visible-seed accuracy is \(2/5\). Use the same fixed prediction outside the five witnesses in both realizations. Both sampling schemes give the same kernel and hidden-seed accuracy. Their visible-seed accuracies differ because the five predictions depend on one another differently. Optimizing over realizations gives \(2/5\) in the visible game, the deterministic optimum of this cycle, and optimizing over kernels gives \(1/2\) in the hidden game.
\end{example}

Suppose the visible attacker must choose its perturbation measurably as a function of the seed. For each conflicting pair, fix one point shared by its attack sets. Also fix a default point in each \(B_i\). For atom \(i\), list its default point and the shared points for all its conflicts in a fixed order. Choose the first point where the classifier predicts the wrong label, using the default if all predictions are correct. If the prediction at each listed point is measurable in the seed, this countably valued choice is measurable. On each draw, two conflicting atoms cannot both pass the test at their shared point. The atoms that pass therefore form an independent set with total weight at most \(\alpha_p(H)\). A deterministic optimal classifier attains this bound.

\section{Conflict Hypergraphs and Compact Packing Programs}
\label{ap:sec:hypergraph}
A conflict edge groups atoms with different true labels that can all be perturbed to the same input.

\begin{definition}
For the canonical instance, let \(H=(V,\E)\), where
\begin{equation}
 e\in\E
 \quad\Longleftrightarrow\quad
 \begin{cases}
 \varnothing\ne e\subseteq V,\quad |e|<\infty,\\
 |\{y_i:i\in e\}|=|e|,\\
 \displaystyle\bigcap_{i\in e}B_i\ne\varnothing.
 \end{cases}
 \label{ap:eq:edge-definition}
\end{equation}
\end{definition}

Each atom forms a singleton edge because its attack set is nonempty. An edge contains at most one atom per label, so the hypergraph has rank (maximum edge size) at most \(K\). There are only countably many edges because \(V\) has only countably many finite subsets. Every nonempty subset of an edge retains its common attack point, giving
\begin{equation}
 e\in\E,
 \quad\varnothing\ne e'\subseteq e
 \quad\Longrightarrow\quad e'\in\E.
 \label{ap:eq:downward}
\end{equation}

Let \(a_i\) indicate whether atom \(i\) is selected, and let \(z_i\) denote a proposed lower bound on its success probability. The integral and fractional packing constraints are
\begin{align}
 \I(H)&=\left\{a\in\{0,1\}^{V}:\sum_{i\in e}a_i\le1\ \forall e\in\E\right\},
 \label{ap:eq:I}\\
 \Q(H)&=\left\{z\in[0,1]^{V}:\sum_{i\in e}z_i\le1\ \forall e\in\E\right\}.
 \label{ap:eq:Q}
\end{align}
The largest population-weighted objectives over these two sets are defined by
\begin{align}
 \alpha_p(H)&=\sup_{a\in\I(H)}\sum_{i\in V}p_i a_i,
 \label{ap:eq:alpha-sup}\\
 \alpha_p^*(H)&=\sup_{z\in\Q(H)}\sum_{i\in V}p_i z_i.
 \label{ap:eq:alphastar-sup}
\end{align}

\begin{proposition}
\label{ap:prop:maximal-edges}
Let \(\E_{\max}\) consist of the edges of \(H\) that are not contained in any larger edge. Then
\begin{align*}
 \I(H)&=\left\{a\in\{0,1\}^{V}:\sum_{i\in m}a_i\le1\ \forall m\in\E_{\max}\right\},\\
 \Q(H)&=\left\{z\in[0,1]^{V}:\sum_{i\in m}z_i\le1\ \forall m\in\E_{\max}\right\}.
\end{align*}
For an integral solution, it also suffices to forbid selecting both vertices of any conflicting pair. For a finite \(F\subseteq V\), the induced edge family is the nonempty downward closure of
\[
 \{m\cap F:m\in\E_{\max},\ m\cap F\ne\varnothing\}.
\]
To form the constraints on \(F\) from stored global maximal edges, intersect each edge with \(F\) before removing redundant rows. An edge that extends outside \(F\) can still impose a constraint on the vertices inside \(F\).
\end{proposition}

\begin{proof}
If an edge \(e\) is contained in a larger edge, replace it by that larger edge. Each replacement adds at least one vertex, and an edge has at most \(K\) vertices. Iteration therefore reaches a maximal edge after at most \(K-|e|\) enlargements. If \(e\subseteq m\) and the variables are nonnegative, then
\[
 \sum_{i\in e}z_i\le\sum_{i\in m}z_i,
\]
so the maximal-edge constraint implies the constraint for \(e\). Conversely, any solution that satisfies every edge constraint also satisfies those for maximal edges. This applies to both integral and fractional solutions.

For a binary vector, an edge contains at most one selected vertex if and only if no two of its vertices are simultaneously selected. Downward closure guarantees that every pair inside an edge is itself a conflict edge, so pairwise inequalities suffice for \(\I(H)\). They do not suffice for \(\Q(H)\), as Proposition~\ref{ap:prop:pairwise} shows.

Now fix finite \(F\). If \(e\in\E_F\), the first paragraph gives a maximal \(m\supseteq e\), hence \(e\subseteq m\cap F\). Conversely, every nonempty \(m\cap F\) is a nonempty subset of an edge and therefore belongs to \(\E_F\). Taking the downward closure gives exactly \(\E_F\). To see what happens if we discard edges that extend outside \(F\), suppose the only non-singleton global maximal edge is \(\{1,2,3\}\) and take \(F=\{1,2\}\). The induced problem contains \(\{1,2\}\). Discarding the global edge would remove this constraint. With weights \(p_1=p_2=1/3\), the correct prefix value is \(1/3\), whereas the naive formulation gives \(2/3\).
\end{proof}

\begin{lemma}
\label{ap:lem:compactness}
Equip \(\{0,1\}^{V}\) and \([0,1]^V\) with their product topologies. The feasible sets \(\I(H)\) and \(\Q(H)\) are compact, and
\[
 \Phi_p(z)=\sum_{i\in V}p_i z_i
\]
is continuous on \([0,1]^V\). Both suprema in \eqref{ap:eq:alpha-sup}--\eqref{ap:eq:alphastar-sup} are attained.
\end{lemma}

\begin{proof}
For each \(e\in\E\), the map \(z\mapsto\sum_{i\in e}z_i\) depends continuously on finitely many coordinates. Each edge inequality therefore defines a closed set. Intersecting these sets inside either compact product space gives a compact feasible set. When \(V\) is finite the objective is a finite sum of continuous functions. For \(V=\N\), let
\[
 \Phi_{p,m}(z)=\sum_{i=1}^m p_i z_i,
 \qquad T_m=\sum_{i>m}p_i.
\]
Each partial objective \(\Phi_{p,m}\) is continuous. For every candidate vector, the omitted contribution is bounded by the total probability of the omitted atoms, so
\[
 \sup_{z\in[0,1]^\N}|\Phi_p(z)-\Phi_{p,m}(z)|
 \le T_m\longrightarrow0.
\]
Thus \(\Phi_p\) is a uniform limit of continuous functions. It attains its maximum on each compact feasible set.
\end{proof}

\begin{remark}
For \(V=\N\), the metric
\[
 d(z,z')=\sum_{i=1}^\infty2^{-i}|z_i-z_i'|
\]
induces the product topology on the cube. Every maximizing sequence therefore has a coordinatewise convergent subsequence in its feasible set. The uniform tail bound shows that the objective at this limit equals the limit of the objectives, which is the optimal value.
\end{remark}

\section{Exact Countable Packing Theorem}
\label{ap:sec:main-proof}
Every classifier has a feasible vector of robust successes. Conversely, for each feasible vector we construct a measurable classifier whose robust success at each atom is at least the corresponding entry.

\begin{theorem}
\label{ap:thm:exact}
For every canonical finite or countably atomic instance,
\begin{align}
 A^*_{\Det}(\Prob;\B)&=\alpha_p(H),
 \label{ap:eq:det-exact-accuracy}\\
 R^*_{\Det}(\Prob;\B)&=1-\alpha_p(H),
 \label{ap:eq:det-exact}\\
 A^*_{\Ran}(\Prob;\B)&=\alpha_p^*(H),
 \label{ap:eq:ran-exact-accuracy}\\
 R^*_{\Ran}(\Prob;\B)&=1-\alpha_p^*(H),
 \label{ap:eq:ran-exact}\\
 \RG(\Prob;\B)&=\alpha_p^*(H)-\alpha_p(H).
 \label{ap:eq:gap-exact}
\end{align}
A measurable deterministic classifier attains the first accuracy optimum, and a measurable randomized classifier attains the second.
\end{theorem}

\begin{proof}

\textit{Starting from a deterministic classifier.}
Let \(f:\X\to[K]\) be a measurable classifier. Its robust success at atom \(i\) is
\[
 a_i(f)=s_i(f)=\inf_{u\in B_i}\one\{f(u)=y_i\}.
\]
If \(a_i(f)=1\), then \(f(u)=y_i\) for every \(u\in B_i\). Fix \(e\in\E\) and choose \(u_e\in\bigcap_{i\in e}B_i\). If distinct \(i,j\in e\) both had \(a_i(f)=a_j(f)=1\), then
\[
 f(u_e)=y_i\ne y_j=f(u_e),
\]
which would assign two labels to the same point. Hence \(a(f)\in\I(H)\) and
\[
 A_{\Det}(f;\Prob,\B)=\sum_i p_i a_i(f)\le\alpha_p(H).
\]
Taking the supremum over \(f\) gives \(A^*_{\Det}\le\alpha_p(H)\).

\textit{Building a classifier from a binary solution.}
Given \(a\in\I(H)\), let the union of the selected attack sets for class \(c\) be
\[
 U_c=\bigcup_{i:a_i=1,\ y_i=c}B_i.
\]
Each union is finite or countable and therefore measurable. If \(c\ne d\) and \(u\in U_c\cap U_d\), two selected atoms \(i,j\) with labels \(c,d\) share the attack point \(u\in B_i\cap B_j\). Their edge \(\{i,j\}\in\E\) would have \(a_i+a_j=2\), violating its constraint. Thus the regions \(U_c\) are pairwise disjoint. Define the classifier by
\[
 f_a(u)=
 \begin{cases}
 c,&u\in U_c\text{ for some }c,\\
 1,&u\notin\bigcup_{c=1}^K U_c.
 \end{cases}
\]
This map is well defined and measurable. If \(a_i=1\), then \(B_i\subseteq U_{y_i}\), so \(s_i(f_a)=1\). Consequently
\[
 A_{\Det}(f_a;\Prob,\B)\ge\sum_i p_i a_i.
\]
Lemma~\ref{ap:lem:compactness} gives a maximizing \(a^*\). Its classifier \(f_{a^*}\) attains \(A^*_{\Det}=\alpha_p(H)\).

\textit{Starting from a randomized classifier.}
Let \(q:\X\to\Delta_K\) be a measurable randomized classifier. Its worst-case probability of the correct label at atom \(i\) is
\[
 z_i(q)=s_i(q)=\inf_{u\in B_i}q_{y_i}(u).
\]
Fix \(e\in\E\) and \(u_e\in\bigcap_{i\in e}B_i\). Since the labels in \(e\) are distinct,
\[
 \sum_{i\in e}z_i(q)
 \le\sum_{i\in e}q_{y_i}(u_e)
 \le\sum_{c=1}^Kq_c(u_e)=1.
\]
Thus \(z(q)\in\Q(H)\), and
\[
 A_{\Ran}(q;\Prob,\B)=\sum_i p_i z_i(q)\le\alpha_p^*(H).
\]
Therefore \(A^*_{\Ran}\le\alpha_p^*(H)\).

\textit{Building a randomized classifier from a fractional solution.}
Let \(z\in\Q(H)\). For each class, define
\begin{equation}
 g_c(u)=\sup\{z_i:y_i=c,\ u\in B_i\}
 =\sup_{i:y_i=c}z_i\one_{B_i}(u),
 \label{ap:eq:g-definition}
\end{equation}
where the empty supremum is zero. Each term is measurable, and a supremum over countably many such terms is measurable.

At any attack point, the probabilities requested by the different classes satisfy
\begin{equation}
 \sum_{c=1}^K g_c(u)\le1
 \qquad\text{for every }u\in\X.
 \label{ap:eq:g-budget}
\end{equation}
Fix \(u\) and \(\eta>0\), and set \(C(u)=\{c:g_c(u)>0\}\). If \(C(u)=\varnothing\), the sum is zero. Otherwise, for each \(c\in C(u)\), choose an atom \(i_c\) satisfying
\[
 y_{i_c}=c,
 \qquad u\in B_{i_c},
 \qquad z_{i_c}>g_c(u)-\eta/K.
\]
The selected atoms have distinct labels and all contain \(u\) in their attack sets, so \(e_u=\{i_c:c\in C(u)\}\in\E\). The constraint for this edge gives
\[
 \sum_{c\in C(u)}z_{i_c}\le1,
\]
and therefore
\[
 \sum_{c=1}^K g_c(u)
 <\sum_{c\in C(u)}z_{i_c}+\eta
 \le1+\eta.
\]
Letting \(\eta\downarrow0\) proves \eqref{ap:eq:g-budget}.

Assign the remaining probability to class 1 as follows.
\begin{align}
 q_1^z(u)&=g_1(u)+1-\sum_{c=1}^K g_c(u),
 \label{ap:eq:q1}\\
 q_c^z(u)&=g_c(u),\qquad c=2,\ldots,K.
 \label{ap:eq:qc}
\end{align}
The components of \(q^z:\X\to\Delta_K\) are measurable, nonnegative, and sum to one, so they define a measurable randomized classifier. For every atom \(i\) and every \(u\in B_i\),
\[
 q^z_{y_i}(u)\ge g_{y_i}(u)\ge z_i.
\]
Hence \(s_i(q^z)\ge z_i\) and
\[
 A_{\Ran}(q^z;\Prob,\B)\ge\sum_i p_i z_i.
\]
For a maximizing vector \(z^*\), this inequality and the upper bound give \(A^*_{\Ran}=\alpha_p^*(H)\). The constructed classifier \(q^{z^*}\) therefore attains the optimum. The risk and gap identities follow from \(R=1-A\).
\end{proof}

\begin{remark}
For any \(z\in\Q(H)\), the construction gives \(s_i(q^z)\ge z_i\) at every atom. Consider two atoms with different labels and the same singleton attack set in a two-class problem. Their success vectors have the form \((t,1-t)\). Thus \((0,0)\) is feasible, although no classifier has this success vector. A vector in \([0,1]^V\) is feasible exactly when some classifier meets or exceeds all its entries. For an optimal \(z^*\), we have \(s_i(q^{z^*})=z_i^*\) for each \(i\). A strict improvement at even one atom would increase the objective because every \(p_i\) is positive. The same reasoning applies to optimal integral vectors.

The worst-case success need not occur at any available perturbation. For example, let \(B_i=(0,1)\), \(y_i=1\), and \(q_1(u)=u\) there with \(K=2\). Then \(s_i(q)=0\), although every available perturbation has positive success probability.
\end{remark}

\section{Structural Consequences}
\label{ap:sec:structure}

\subsection{Universal half-gap bound}
\begin{corollary}
\label{ap:cor:half}
Every instance satisfies
\[
 0\le\RG(\Prob;\B)
 \le\min\{\alpha_p^*(H),1-\alpha_p^*(H)\}
 \le\frac12.
\]
As the finite number of labels varies, gaps can approach \(1/2\) arbitrarily closely, even for laws with countably infinitely many positive-mass atoms.
\end{corollary}

\begin{proof}
Let \(z^*\) maximize the fractional objective and set \(S=\{i:z_i^*>1/2\}\). No hyperedge contains two vertices of \(S\), so \(\one_S\in\I(H)\). Coordinatewise,
\[
 \one_S(i)\ge2z_i^*-1.
\]
Multiplying by \(p_i\), summing, and using \(\sum_i p_i=1\) gives
\[
 \alpha_p(H)\ge2\alpha_p^*(H)-1.
\]
Thus \(\RG\le1-\alpha_p^*\). Since \(\alpha_p\ge0\), also \(\RG\le\alpha_p^*\).

Following \citet{heredia2025unveiling}, fix \(n\ge2\) and take \(n\) equally weighted atoms with distinct labels. Give each unordered pair \(\{i,j\}\) its own witness \(w_{ij}=w_{ji}\) and each atom its own private point \(s_i\), with all these points distinct. Set
\[
 B_i=\{s_i\}\cup\{w_{ij}:j\ne i\}.
\]
Every pair of attack sets shares its own witness, and no three share a point. The conflict graph is therefore \(K_n\), with no higher-order edges. An integral solution selects at most one atom, giving value \(1/n\). The vector \(z_i=1/2\) is feasible, and summing all pair inequalities gives
\[
 (n-1)\sum_{i=1}^n z_i
 \le \binom n2,
\]
so the fractional value is exactly \(1/2\). The gap \(1/2-1/n\) tends to \(1/2\). For a law with infinitely many atoms, multiply the original weights by \(1-\eps\) and add a disjoint countably infinite family of isolated atoms of total mass \(\eps\), for example with masses \(\eps2^{-m}\). All these atoms can be selected in both programs, so the new gap is \((1-\eps)(1/2-1/n)\). Letting \(n\to\infty\) and then \(\eps\downarrow0\) gives the same supremum.
\end{proof}

\subsection{Binary collapse}
\begin{corollary}
\label{ap:cor:binary}
If \(K=2\), then \(\RG(\Prob;\B)=0\) for every canonical finite or countably atomic instance.
\end{corollary}

\begin{proof}
Every non-singleton edge has size two and joins atoms with different labels. The two labels therefore define the two sides of a bipartite graph. For any finite \(F\subseteq V\), the edge-vertex incidence matrix of the induced graph is totally unimodular. Adding coordinate bounds preserves integrality \citep{schrijver2003combinatorial}. Thus every vertex of the finite feasible polytope is the indicator of a stable set, and
\[
 \alpha_{p_F}^*(H_F)=\alpha_{p_F}(H_F).
\]
For an increasing exhaustion \(F_m\uparrow V\), the tail theorem in Section~\ref{ap:sec:tail} gives
\[
 \RG(\Prob;\B)=\lim_{m\to\infty}
 \bigl[\alpha_{p_{F_m}}^*(H_{F_m})-\alpha_{p_{F_m}}(H_{F_m})\bigr]=0.
\]
\end{proof}

\subsection{Higher-order edges and label-simplicity}
\begin{proposition}
\label{ap:prop:pairwise}
Take three equally weighted atoms with three distinct labels and one common attack point. The pairwise-only relaxation has fractional value \(1/2\), integral value \(1/3\), and gap \(1/6\). The correct conflict hypergraph also contains the triple edge, whose constraint gives fractional value \(1/3\) and gap zero.
\end{proposition}

\begin{proof}
The pair inequalities admit \(z=(1/2,1/2,1/2)\). Their sum gives \(2\sum_i z_i\le3\), so the fractional optimum is \(1/2\). An integral solution can select any one vertex, giving value \(1/3\), and cannot select two. Adding the triple constraint \(\sum_i z_i\le1\) bounds the equally weighted fractional objective by \(1/3\), which selecting one vertex attains.
\end{proof}

With unequal weights, deleting the triple constraint can enlarge the feasible set while leaving the optimum unchanged. For weights \((4/5,1/10,1/10)\), the two pair constraints involving vertex 1 give \(z_2,z_3\le1-z_1\). The objective is therefore at most \(1/5+3z_1/5\le4/5\). Selecting vertex 1 attains this value with or without the triple constraint. Proposition~\ref{ap:prop:maximal-edges} identifies constraints that suffice for all nonnegative objectives and explains how to restrict them to a prefix.

Intersecting attack sets can share a label. If \(y_i=y_j=c\), a classifier can set \(q_c=1\) on \(B_i\cup B_j\) and succeed on both atoms at every perturbation. A hyperedge containing both would count the same class probability twice.

\section{Sharp Finite Exhaustion and Certificates}
\label{ap:sec:tail}
Solving the two packing problems on a finite set of atoms bounds both population optima and their gap. The error bounds use only the total mass of the omitted atoms.

For finite \(F\subseteq V\), let
\[
 H_F=(F,\E_F),
 \qquad \E_F=\{e\in\E:e\subseteq F\},
\]
and retain the original, unnormalized weights. Define
\begin{align}
 \alpha_F&=\alpha_{p_F}(H_F),
 &\alpha_F^*&=\alpha_{p_F}^*(H_F),
 \label{ap:eq:finite-values}\\
 \Delta_F&=\alpha_F^*-\alpha_F,
 &\tau(F)&=\sum_{i\notin F}p_i.
 \label{ap:eq:delta-tau}
\end{align}

\begin{theorem}
\label{ap:thm:tail}
For every finite \(F\subseteq V\),
\begin{align}
 0\le\alpha_p(H)-\alpha_F&\le\tau(F),
 \label{ap:eq:tail-int}\\
 0\le\alpha_p^*(H)-\alpha_F^*&\le\tau(F),
 \label{ap:eq:tail-frac}\\
 |\RG(\Prob;\B)-\Delta_F|&\le\tau(F).
 \label{ap:eq:tail-gap}
\end{align}
If \(F_m\uparrow V\) is any increasing sequence of finite sets covering all atoms, then
\begin{align*}
 \alpha_{F_m}&\to\alpha_p(H),
 &\alpha_{F_m}^*&\to\alpha_p^*(H),\\
 \Delta_{F_m}&\to\RG(\Prob;\B).
\end{align*}
The coefficient one in \eqref{ap:eq:tail-gap} is optimal.
\end{theorem}

\begin{proof}
Let \(a\in\I(H_F)\), and let \(\bar a\) equal \(a\) on \(F\) and zero elsewhere. For any global edge \(e\), either \(e\cap F=\varnothing\) or \(e\cap F\in\E_F\) by downward closure \eqref{ap:eq:downward}. Hence
\[
 \sum_{i\in e}\bar a_i=\sum_{i\in e\cap F}a_i\le1.
\]
Thus zero extension maps \(\I(H_F)\) into \(\I(H)\), and the same argument maps \(\Q(H_F)\) into \(\Q(H)\). Therefore \(\alpha_F\le\alpha_p(H)\) and \(\alpha_F^*\le\alpha_p^*(H)\).

Let \(a^*\) and \(z^*\) be global optimizers. Their restrictions to \(F\) are feasible for the induced programs, so
\begin{align*}
 \alpha_p(H)
 &=\sum_{i\in F}p_i a_i^*+\sum_{i\notin F}p_i a_i^*
 \le\alpha_F+\tau(F),\\
 \alpha_p^*(H)
 &=\sum_{i\in F}p_i z_i^*+\sum_{i\notin F}p_i z_i^*
 \le\alpha_F^*+\tau(F).
\end{align*}
Set
\[
 d_F=\alpha_p(H)-\alpha_F,
 \qquad d_F^*=\alpha_p^*(H)-\alpha_F^*.
\]
Both increments lie in \([0,\tau(F)]\), and
\[
 \RG(\Prob;\B)-\Delta_F=d_F^*-d_F.
\]
The two increments differ by at most \(\tau(F)\), proving \eqref{ap:eq:tail-gap}. Along an exhaustion, countable additivity gives \(\tau(F_m)\downarrow0\), so all three errors tend to zero.

Proposition~\ref{ap:prop:tail-sharp} gives an instance that attains the bound.
\end{proof}

\begin{proposition}
\label{ap:prop:tail-sharp}
There is a six-atom, three-class instance and a five-vertex prefix \(F\) for which
\[
 |\RG(\Prob;\B)-\Delta_F|=\tau(F)=\frac1{11}.
\]
\end{proposition}

\begin{proof}
Let the feature space be the finite discrete set
\[
 \X=\{x_1,\ldots,x_6,w_1,\ldots,w_5\}.
\]
For prefix vertices \(1,\ldots,5\), take labels
\[
 (y_1,y_2,y_3,y_4,y_5)=(1,2,3,1,2),
\]
weights \(p_r=2/11\), and the following attack sets, indexing the witnesses modulo five.
\[
 B_1=\{w_5,w_1\},\qquad
 B_r=\{w_{r-1},w_r\}\quad(r=2,\ldots,5).
\]
Add vertex six with label \(y_6=3\), weight \(p_6=1/11\), and attack set \(B_6=\{w_4\}\). Let \(F=\{1,2,3,4,5\}\). Its pairwise conflicts form the cycle \(C_5\), with no larger edges, so
\[
 \alpha_F=2\cdot\frac2{11}=\frac4{11},
 \qquad
 \alpha_F^*=\frac52\cdot\frac2{11}=\frac5{11},
 \qquad
 \Delta_F=\frac1{11}.
\]

In the full instance, the compatible set \(\{1,3,6\}\) has weight \(5/11\). To bound the fractional value from above, assign dual weight \(1/11\) to each of the five hyperedges
\[
 \{1,2\},\quad \{2,3\},\quad \{3,4\},\quad
 \{5,1\},\quad \{4,5,6\},
\]
and zero to every other edge. Each prefix vertex receives twice this weight and vertex six receives it once. The resulting dual weights cover each vertex by exactly its required weight and sum to \(5/11\). Hence
\[
 \alpha_p(H)=\alpha_p^*(H)=\frac5{11},
 \qquad \RG(\Prob;\B)=0.
\]
Because \(\tau(F)=p_6=1/11\), equality holds in the tail bound.
\end{proof}

The bound can also be attained with infinitely many atoms. Replace vertex six by countably many atoms at distinct input points, all with label 3 and attack set \(\{w_4\}\), whose positive weights \(t_j\) sum to \(1/11\). Vertices 1 and 3 and all the new atoms can be selected together, giving weight \(5/11\). Keep the four pair weights from the preceding dual certificate. For each new atom \(j\), assign weight \(t_j\) to its triple with vertices 4 and 5. The sum of the weighted constraints bounds every feasible objective by \(5/11\). Monotone convergence justifies the countable sum because every term is nonnegative. The prefix and its tail mass are unchanged.

\subsection{Detecting a positive population gap}
\begin{corollary}
\label{ap:cor:positivity}
For every increasing finite exhaustion \(F_m\uparrow V\),
\begin{align}
 \RG(\Prob;\B)=0
 &\Longleftrightarrow \Delta_{F_m}\to0,
 \label{ap:eq:zero-eq}\\
 \RG(\Prob;\B)>0
 &\Longleftrightarrow
 \exists\eta>0\ \exists m_0\ \forall m\ge m_0:\Delta_{F_m}\ge\eta,
 \label{ap:eq:positive-eventual}\\
 \RG(\Prob;\B)>0
 &\Longleftrightarrow
 \exists m:\Delta_{F_m}>\tau(F_m).
 \label{ap:eq:positive-finite}
\end{align}
For every finite \(F\),
\begin{equation}
 \begin{aligned}
 \max\{0,\Delta_F-\tau(F)\}
 &\le\RG(\Prob;\B)\\
 &\le\min\left\{\frac12,\Delta_F+\tau(F)\right\}.
 \end{aligned}
 \label{ap:eq:tail-certificate}
\end{equation}
\end{corollary}

\begin{proof}
The first two equivalences follow from \(\Delta_{F_m}\to\RG\). The error bound in Theorem~\ref{ap:thm:tail} and the bounds from zero to one half in Corollary~\ref{ap:cor:half} give \eqref{ap:eq:tail-certificate}. If \(\Delta_{F_m}>\tau(F_m)\), the lower bound on the population gap is positive. Conversely, if \(\RG=\delta>0\), choose \(m\) with \(\tau(F_m)<\delta/2\). Then
\[
 \Delta_{F_m}\ge\delta-\tau(F_m)>\tau(F_m).
\]
\end{proof}

\subsection{Error from unobserved tail geometry}
Here the observed data consist of the finite induced hypergraph, the original weights on its vertices, and the total omitted mass.

\begin{proposition}
\label{ap:prop:indistinguishability}
Fix the first \(M\) components of the countable \(C_5\) construction in Section~\ref{ap:sec:examples}. Suppose an estimator observes only \((H_{F_M},p_{F_M},\tau(F_M))\). Two canonical extensions with these same observations have full randomization gaps differing by \(\tau(F_M)/10\). Any estimator using these observations has worst-case absolute error at least \(\tau(F_M)/20\) over the two extensions.
\end{proposition}

\begin{proof}
In the first extension, disjoint \(C_5\) components fill the omitted mass and contribute a total gap of \(\tau(F_M)/10\). In the second, assign the same mass to a disjoint countable family of binary or isolated atoms. A binary component has zero gap by Corollary~\ref{ap:cor:binary}, and isolated atoms contribute equally to both accuracies. Both extensions give the estimator the same prefix and tail mass. Its estimate must differ from at least one true gap by at least half the difference between the two.
\end{proof}

\begin{proposition}
\label{ap:prop:minimax-tail}
There is a finite prefix for which two extensions give the same observed summary \((H_F,p_F,\tau(F))\) and full gaps \(\Delta_F-\tau(F)\) and \(\Delta_F+\tau(F)\). No estimator using only that summary can guarantee an absolute error smaller than the omitted mass on every instance. Using the prefix gap guarantees an error at most the omitted mass.
\end{proposition}
\begin{proof}
Work with integer weights whose total will be 26 after adding the tail vertex. Give each vertex of a five-cycle weight 4 and assign labels \((2,3,1,2,3)\) in order from vertex 1 to vertex 5. Add a vertex \(a\) of weight 5 and label 1 whose attack set contains the witnesses of edges \(12,45,51\) and a private point. The other two edge witnesses still belong only to their original pairs. Excluding \(a\) permits at most two cycle vertices, of total weight 8. Selecting \(a\) permits only vertex 3 alongside it, giving weight 9. Multiplying each of the five shared-witness inequalities by 2 and adding gives
\[
 4\sum_{r=1}^5 z_r+6z_a\le10 .
\]
Setting every cycle coordinate to one half and \(z_a=0\) attains fractional weight 10.

Add a tail vertex \(t\) of weight 1. In the first extension it has label 1 and shares only the witness of edge \(12\). The compatible set \(\{a,3,t\}\) has weight 10. In the preceding upper bound, transfer one unit of dual weight from constraint \(\{1,2,a\}\) to constraint \(\{1,2,t\}\). Each cycle vertex now receives total dual weight 4, \(a\) receives 5, and \(t\) receives 1. The resulting bound of 10 therefore matches the integral value. In the second extension \(t\) has label 3 and shares only the private witness of \(a\). Selecting \(a\) excludes \(t\), so the integral weight is at most 9. Excluding \(a\) permits at most two cycle vertices and the tail vertex, again of total weight at most 9. The original half-vector together with \(z_t=1\) is feasible and gives fractional weight 11, the prefix maximum plus the tail weight. Take all input points distinct and use different witnesses except where a shared point was specified.

Dividing by 26 gives prefix gap and tail mass \(1/26\). The full gaps are 0 and \(2/26\), respectively. From the common summary, any single estimate errs by at least \(1/26\) on one extension. Theorem~\ref{ap:thm:tail} shows that using \(\Delta_F\) always keeps the error within the omitted mass.
\end{proof}

\section{Finite Primal--Dual Certificates and Infinite Programs}
\label{ap:sec:dual}
Bounds from a finite solve can certify a gap for the full population. To certify a positive gap, we need a lower bound on the fractional optimum and an upper bound on the integer optimum.

For finite \(F\), let \(M_F\) be the edge--vertex incidence matrix of all edges in \(\E_F\), including singletons. Its singleton rows impose \(z_i\le1\). The finite fractional program and its dual are
\begin{align}
 \alpha_F^*
 &=\max\{p_F^\top z:z\ge0,\ M_Fz\le\one\},
 \label{ap:eq:finite-primal}\\
 &=\min\{\one^\top\lambda:\lambda\ge0,\ M_F^\top\lambda\ge p_F\}.
 \label{ap:eq:finite-dual}
\end{align}
Both programs are feasible and have finite optimal values, so finite-dimensional strong duality applies. A solver may store only the non-singleton rows \(M'\) and impose \(z_i\le1\) as variable bounds. In that formulation, the dual assigns multipliers \(s\ge0\) to these bounds. Its constraints are \(M'{}^\top\lambda+s\ge p_F\) and \(\lambda\ge0\), and its objective is \(\one^\top\lambda+\one^\top s\). The integral value is
\[
 \alpha_F=\max\{p_F^\top a:a\in\{0,1\}^{F},\ M_Fa\le\one\}.
\]

\begin{proposition}
\label{ap:prop:inexact}
Let \(a_F\) be a feasible integer solution, \(z_F\) a feasible fractional solution, and \(\lambda_F\) a feasible solution to the fractional dual. Suppose \(U_F^{\rm IP}\ge\alpha_F\) is a certified upper bound on the integer optimum. Then
\begin{align}
 \RG(\Prob;\B)
 &\ge\max\{0,p_F^\top z_F-U_F^{\rm IP}-\tau(F)\},
 \label{ap:eq:inexact-lower}\\
 \RG(\Prob;\B)
 &\le\min\left\{\frac12,\one^\top\lambda_F-p_F^\top a_F+\tau(F)\right\}.
 \label{ap:eq:inexact-upper}
\end{align}
A feasible integer solution bounds the integer optimum from below and enters the upper bound on the population gap. The lower bound on the gap uses a certified upper bound on the integer optimum.
\end{proposition}

\begin{proof}
Feasibility and weak duality give
\[
 p_F^\top z_F\le\alpha_F^*\le\one^\top\lambda_F,
 \qquad
 p_F^\top a_F\le\alpha_F\le U_F^{\rm IP}.
\]
Insert these inequalities into the two sides of \eqref{ap:eq:tail-certificate}.
\end{proof}

\begin{proposition}
\label{ap:prop:width}
Let \(a_F,z_F,\lambda_F,U_F^{\rm IP}\) satisfy the hypotheses of Proposition~\ref{ap:prop:inexact} and take \(\widehat\tau(F)\ge\tau(F)\). Define the endpoints before intersecting with \([0,1/2]\) by
\begin{align*}
 L_F&=p_F^\top z_F-U_F^{\rm IP}-\widehat\tau(F),\\
 U_F&=\one^\top\lambda_F-p_F^\top a_F+\widehat\tau(F).
\end{align*}
Then
\begin{equation}
 U_F-L_F=
 \bigl(\one^\top\lambda_F-p_F^\top z_F\bigr)
 +\bigl(U_F^{\rm IP}-p_F^\top a_F\bigr)
 +2\widehat\tau(F).
 \label{ap:eq:width}
\end{equation}
All three terms are nonnegative. They measure, in order, the gap between the two LP bounds, the gap between the given integer bounds, and twice the supplied upper bound on the omitted mass.
\end{proposition}

\begin{proof}
The identity follows by expansion. Fractional primal and dual feasibility give \(p_F^\top z_F\le\one^\top\lambda_F\), and the certified integer bounds give \(p_F^\top a_F\le\alpha_F\le U_F^{\rm IP}\). The tail term is nonnegative by definition.
\end{proof}

\begin{proposition}
\label{ap:prop:rational-repair}
Let \(H_F\) be the hypergraph on a nonempty finite set \(F\). The stored rows \(\mathcal W\) must be edges of \(H_F\), and each non-singleton edge of \(H_F\) must lie in at least one stored row. For \(r\in\mathbb Q_{\ge0}^F\), define
\[
 D=\max\left\{1,\max_{i\in F}r_i,\max_{w\in\mathcal W}\sum_{i\in w}r_i\right\},
 \qquad z_i=r_i/D,
\]
taking the final maximum as zero when \(\mathcal W\) is empty. Then \(z\in\Q(H_F)\). For positive integer weights \(v_i\), set \(W=\sum_{i\in F}v_i\). If \(I\) is the exact integer optimum for the same \(H_F\) with weights \(v_i\), then
\[
 d=\frac{\sum_{i\in F}v_i z_i-I}{W}
\]
is an exact rational lower bound on the gap for the conditional weights \(v_i/W\). In particular, \(d>0\) certifies a positive gap for that finite probability distribution.
\end{proposition}

\begin{proof}
Dividing by \(D\) gives \(0\le z_i\le1\) and makes the sum on each stored row at most one. Since \(z\ge0\), the sum on any edge contained in a stored row is also at most one. Thus \(z\) is feasible for \(H_F\). Its rational objective gives a lower bound on the fractional optimum, and \(I/W\) is the exact integer optimum for the same weights.
\end{proof}
\begin{example}
\label{ap:ex:missing-row}
Three atoms of distinct labels and equal weights share a point \(t\). Give each pair a second witness specific to that pair. If only the three pair constraints are stored, assigning \(1/2\) to each atom satisfies all three with \(D=1\). The sum on the missing triple exceeds one. The pair constraints alone suggest a gap of \(1/6\). With the triple included, the fractional and integer optima both equal \(1/3\).
\end{example}

If the original prefix weights are \(p_i=c_Fv_i/W\), where \(c_F=\sum_{i\in F}p_i=1-\tau(F)>0\), both finite optima scale by \(c_F\). A nonnegative conditional margin \(d\) therefore certifies the full lower bound \(\max\{0,c_Fd-\tau(F)\}\). In the six-atom example of Proposition~\ref{ap:prop:tail-sharp}, conditioning on the cycle gives a margin of \(1/10\), and the tail has mass \(1/11\). Subtracting this mass from the conditional margin gives the false lower bound \(1/110\) for a population with zero gap. Multiplying by \(c_F=10/11\) first gives the correct lower endpoint zero. When the finite objectives are already expressed in the original mass units, use Proposition~\ref{ap:prop:inexact} directly. With empty \(F\) both unnormalized objectives are zero. This certificate uses rational relative weights. The tail theorem allows any positive real weights.

An algorithm that tests whether a given point belongs to an attack set may still be unable to decide whether several attack sets intersect. For example, start with three equally weighted, differently labeled atoms and three separate pair witnesses. For each natural number \(t\), put a new point in the first two attack sets. Put that point in the third set exactly when a specified program halts within \(t\) steps. Membership at every specified point is decidable. There is a triple edge exactly when the program halts. If the program halts, the gap is zero. If it runs forever, the gap is \(1/6\). An algorithm that always recognized positive gaps from these membership tests would therefore recognize the programs that run forever.
The countable programs are
\begin{align}
 \val(\mathrm{IP}_\infty)
 &=\max_{a\in\{0,1\}^{V}}
 \left\{\sum_i p_i a_i:\sum_{i\in e}a_i\le1\ \forall e\in\E\right\},
 \label{ap:eq:ip-infty}\\
 \val(\mathrm{FP}_\infty)
 &=\max_{z\in[0,1]^{V}}
 \left\{\sum_i p_i z_i:\sum_{i\in e}z_i\le1\ \forall e\in\E\right\}.
 \label{ap:eq:fp-infty}
\end{align}
The programs have one variable per atom, so there are finitely many variables when \(V\) is finite and countably many when \(V=\N\). Each constraint involves at most \(K\) coordinates, and \(\sum_i p_i|z_i|\le1\). Theorem~\ref{ap:thm:exact} gives
\[
 \RG(\Prob;\B)=\val(\mathrm{FP}_\infty)-\val(\mathrm{IP}_\infty),
\]
and the tail theorem gives
\[
 \val(\mathrm{FP}_\infty)-\val(\mathrm{IP}_\infty)
 =\lim_{m\to\infty}
 \bigl[\val(\mathrm{FP}_{F_m})-\val(\mathrm{IP}_{F_m})\bigr]
\]
where the gap computed on \(F_m\) differs from the full gap by at most \(\tau(F_m)\). Lemma~\ref{ap:lem:compactness} shows that both countable programs have optimizers. Each dual certificate above uses a finite program. For general infinite linear programming see \citet{anderson1987linear}.

\section{Closed-Form Countable Examples}
\label{ap:sec:examples}
In the following family, we can compute the gap exactly both for the infinite population and for any prefix of complete components. These values also let us check the numerical solver.

\subsection{Five-cycle components with geometrically decreasing masses}
Fix \(K\ge3\), \(\beta\in(0,1)\), and component masses
\[
 \rho_m=(1-\beta)\beta^{m-1},
 \qquad m\ge1.
\]
Let all support symbols \(x_{m,r}\) and witnesses \(w_{m,r}\), with \(r\in\mathbb Z/5\mathbb Z\), be distinct in a countable discrete feature space. Give component \(m\) five atoms of weight \(\rho_m/5\), labels
\[
 (y_{m,0},y_{m,1},y_{m,2},y_{m,3},y_{m,4})=(1,2,3,1,2),
\]
and attack sets
\[
 B_{m,r}=\{w_{m,r-1},w_{m,r}\}.
\]
Each witness belongs to a single component, so all conflicts stay within components. In each component the pair conflicts form the five-cycle \(C_5\), and no three atoms share a witness. Therefore
\begin{align}
 \alpha_m&=\frac{2\rho_m}{5},
 &\alpha_m^*&=\frac{\rho_m}{2},
 &\Delta_m&=\frac{\rho_m}{10}.
 \label{ap:eq:component-values}
\end{align}
The integer solution can select two nonadjacent vertices, and every set of three vertices contains an adjacent pair. For the fractional value, \(z_r=1/2\) is feasible, and summing the five edge constraints gives
\[
 2\sum_{r=0}^4z_r
 =\sum_{r=0}^4(z_r+z_{r+1})\le5.
\]
No constraint links two components. We can therefore optimize each component separately and add the resulting accuracies to obtain
\[
 \alpha_p(H)=\frac25,
 \qquad
 \alpha_p^*(H)=\frac12,
 \qquad
 \RG(\Prob;\B)=\frac1{10}.
\]
For the first \(M\) complete components,
\begin{align}
 \tau(F_M)&=\beta^M,
 &\Delta_{F_M}&=\frac{1-\beta^M}{10},
 &|\RG-\Delta_{F_M}|&=\frac{\beta^M}{10}.
 \label{ap:eq:geometric-prefix}
\end{align}
Here \(\tau(F_M)\) is exactly ten times the absolute prefix error. In the example of Proposition~\ref{ap:prop:tail-sharp}, the prefix error equals the entire omitted mass.

\subsection{Numerical certificate example}
Suppose the finite packing problems and an omitted-mass calculation give
\[
 \alpha_F^*=0.47,
 \qquad \alpha_F=0.41,
 \qquad \tau(F)=0.02,
\]
then \(\Delta_F=0.06\) and
\[
 0.04\le\RG(\Prob;\B)\le0.08.
\]
The finite induced program and an upper bound on the omitted mass suffice to compute this interval.

\section{Limits of Finite-Prefix Classifiers}
\label{ap:sec:audit}
The optimal prefix accuracies converge. The predictions of optimal prefix classifiers can still alternate at a single input.

\subsection{Coordinatewise convergence can change the predicted probability}
Let \(K\ge2\), take distinct support features \(x_i\) and a separate witness \(w\), assign every atom label two, and set \(B_i=\{w\}\). The canonical atoms remain distinct even though the attack sets coincide. Because all labels agree, the conflict hypergraph has only singleton edges. Define feasible vectors
\[
 v_i^{(m)}=\one\{i=m\}.
\]
Then \(v^{(m)}\to0\) coordinatewise. However, at \(w\),
\[
 g_2^{v^{(m)}}(w)=1
 \qquad\text{for all }m,
\]
while \(g_2^0(w)=0\). The corresponding realized classifiers satisfy \(q_2^{v^{(m)}}(w)=1\) but \(q_2^0(w)=0\). Thus \(z\mapsto q^z\) is not continuous from the product topology to pointwise convergence.

The preceding vectors are feasible. To see what happens with optimal classifiers, take two equal-weight atoms with different labels and a single shared attack point. Add a disjoint countable tail of isolated atoms with positive masses. Use prefixes containing both tied atoms. At the shared point alternate between their two labels and classify every retained isolated atom correctly. Every prefix rule is optimal and its prediction at the shared point alternates. For a convergent choice, use the same classifier on every prefix. Choose the first label at the shared point, label every isolated atom correctly, and use a fixed default elsewhere.

\subsection{Infimum and limits}
Without assumptions on the sequence, the following inequality can fail
\[
 \inf_{u\in B_i}\liminf_m f_m(u)
 \ge\limsup_m\inf_{u\in B_i}f_m(u).
\]
Take \(B_i\) to be a singleton and let \(f_m\) alternate between zero and one there. The left side is zero and the right side is one. Using a lower limit on both sides gives the valid inequality
\begin{equation}
 \inf_{u\in B_i}\liminf_m f_m(u)
 \ge\liminf_m\inf_{u\in B_i}f_m(u).
 \label{ap:eq:valid-inf-liminf}
\end{equation}
Indeed, for every fixed \(u\),
\[
 f_m(u)\ge\inf_{v\in B_i}f_m(v),
\]
Taking \(\liminf_m\) and then \(\inf_u\) proves \eqref{ap:eq:valid-inf-liminf}. If \(f_m(u)\to f(u)\) for every \(u\), taking the upper limit at each \(u\) and then the infimum over \(u\) gives
\[
 \limsup_m\inf_{v\in B_i} f_m(v)\le \inf_{u\in B_i} f(u).
\]
Thus pointwise convergence suffices for this one-sided bound.

Suppose \(F_m\uparrow V\) and each kernel \(q_m\) is defined on all of \(\X\) and is optimal on \(F_m\). Assume a subsequence converges to \(q\) at every input. The finite simplex is closed and the pointwise limit of these measurable coordinates is measurable. The preceding inequality gives \(s_i(q)\ge\limsup_j s_i(q_{m_j})\) for every atom. Because every success probability lies in \([0,1]\), Fatou's lemma applied to the failure probabilities gives
\[
 \sum_i p_i s_i(q)\ge \limsup_j\sum_i p_i s_i(q_{m_j}) .
\]
The global accuracy of each \(q_m\) lies between its unnormalized prefix optimum \(\alpha^*_{F_m}\) and \(\alpha_p^*(H)\). Hence \(q\) is globally optimal. For deterministic rules the same argument applies to a pointwise convergent sequence of discrete predictions, using their one-hot coordinates. Theorem~\ref{ap:thm:exact} constructs an optimizer from a single optimal packing.

\section{Norm-ball attacks on a restricted feature domain}
Let \(\X\) be a Borel subset of \(\R^d\) equipped with its relative Borel sigma-algebra. Then \(\X\) is standard Borel. For \(1\le r\le\infty\) and \(\eps\ge0\), define
\begin{align*}
 B_i&=\{u\in\X:\|u-x_i\|_r\le\eps\}\\
 &=\X\cap\overline B_r(x_i,\eps),
 \qquad \eps\ge0.
\end{align*}
Each attack set is relatively closed and contains its center. The edge criterion is
\[
 e\in\E_{r,\eps}
 \quad\Longleftrightarrow\quad
 \begin{cases}
 \varnothing\ne e\subseteq V,\quad |e|<\infty,\\
 |\{y_i:i\in e\}|=|e|,\\
 \displaystyle\X\cap\bigcap_{i\in e}
 \overline B_r(x_i,\eps)\ne\varnothing.
 \end{cases}
\]
For a nonempty finite set \(e\) of atoms with distinct labels, define \(h_e(u)=\max_{i\in e}\|u-x_i\|_r\) and \(R_e=\inf_{u\in\X}h_e(u)\). If \(R_e<\eps\), some point in \(\X\) belongs to all the attack sets. If \(R_e>\eps\), no such point exists. When \(R_e=\eps\), a common point exists exactly when some point attains the infimum. For \(\X=\mathbb R\setminus\{0\}\), centers \(-1,1\), distinct labels and \(\eps=1\), one has \(h_e(u)=1+|u|\) and \(R_e=1\), but no relative witness. A nonempty closed \(\X\subseteq\R^d\) guarantees attainment because the continuous \(h_e\) has bounded sublevel sets. On the full ambient space this gives the usual minimum enclosing radius test.

\begin{example}
\label{ap:ex:relative-domain}
Let \(\X=\{-1,1\}\subset\R\), take atoms \(x_1=-1\) and \(x_2=1\) with distinct labels and weights \(1/2\), and let \(\eps=1\). The relative attack sets are
\[
 B_1=\{-1\},\qquad B_2=\{1\},
\]
so they are disjoint and \(\alpha_p=\alpha_p^*=1\). The ambient closed balls are \([-2,0]\) and \([0,2]\), which meet only at \(0\notin\X\). Counting this point as an allowed attack would add a false pair edge and reduce both packing values to \(1/2\). The actual relative balls give zero optimal risk in both games.
\end{example}

For nonatomic laws, measurability of an uncountable supremum generally requires additional hypotheses \citep{garcia2023multimarginal,garcia2024computing,garcia2026existence}. With repeated queries and a reused random seed, predictions at different inputs can be dependent, as Example~\ref{ap:ex:fixed-kernel} illustrates. General finite set packing is NP-hard. The population certificates use known weights and known or certified attack intersections. The next section treats weights estimated from samples.

\section{Sampling the atom weights}
\label{ext:sample}
Suppose the labeled observations are i.i.d. from a countably supported law \(P\). The attack assignment is fixed and known, and the intersections of the attack sets of observed atoms can be determined. Write \(\widehat P_n\) for the empirical law of \(n\ge1\) observations. Its atoms are the distinct observed feature--label pairs, with masses \(N_i/n\) given by their counts. Solve the integer and fractional packing problems with these weights. The packing theorem turns each solution into a classifier on the full feature domain using only the attack sets of observed atoms. For a law \(Q\), let \(A_D^*(Q)\) and \(A_R^*(Q)\) denote its optimal deterministic and hidden-seed randomized accuracies.

\begin{proposition}
\label{ext:tv}
For two countably supported laws \(P,Q\) with the same feature domain, labels, attack assignment, and rule classes, let \(d=\|P-Q\|_{\rm TV}=\frac12\sum_i|p_i-q_i|\), where the sum counts each atom in the union of the two supports once and an atom absent from either law has mass zero under that law. For either rule class \(J\in\{D,R\}\),
\[
 |A_J^*(P)-A_J^*(Q)|\le d,\qquad
 0\le A_J^*(P)-A_J(P;h_Q)\le2d
\]
for every \(Q\)-optimal rule \(h_Q\). Also \(|\RG(P)-\RG(Q)|\le2d\). We keep the common attack assignment fixed throughout this comparison.
\end{proposition}
\begin{proof}
A fixed rule has the same success probability in \([0,1]\) at an atom under both laws. Its accuracy can increase by at most the total weight gained by atoms and decrease by at most the total weight lost. Each total equals \(d\). Taking suprema gives the first bound. The accuracy of \(h_Q\) under \(P\) is within \(d\) of its accuracy under \(Q\), giving the second bound. The gap is a difference of two optimal accuracies, each of which can change by at most \(d\).
\end{proof}

For \(0<\delta<1\), Theorem~2.1 of \citet{cohen2020learning}, applied to the labeled atoms, gives with probability at least \(1-\delta\)
\begin{equation}
 \|P-\widehat P_n\|_{\rm TV}\le b_n(\delta)
 :=\frac1n\sum_{i:N_i>0}\sqrt{N_i}
    +3\sqrt{\frac{\log(2/\delta)}{2n}} .
 \label{ext:ckw}
\end{equation}
Both empirical rules therefore have excess population risk at most \(2b_n(\delta)\), and the empirical gap differs from the population gap by at most \(2b_n(\delta)\), on the same event. The bound uses the same observations that produced the empirical rules. Almost surely, \(\widehat P_n\) converges to \(P\) in total variation. Indeed, the frequencies of all atoms converge simultaneously. On a fixed finite set they converge in \(\ell^1\), and the sum of absolute errors on its complement is at most the empirical plus the true mass there. Choose the finite set large enough that its complement has arbitrarily small population mass. This proves total variation convergence. Thus the empirical optimal risks and the population risks of the fitted rules converge to the corresponding optimal population risks. The empirical gap converges to the population gap. For fixed \(\delta\), the data-dependent bound \(b_n(\delta)\) also tends to zero almost surely. On any fixed set of \(m\) atoms, Cauchy--Schwarz bounds its contribution to \(n^{-1}\sum\sqrt{N_i}\) by \(\sqrt{m/n}\). On the tail it is at most the empirical tail mass since \(\sqrt{k}\le k\) for integer counts.

\begin{proposition}
\label{ext:validation}
Choose a finite set \(F\) of \(m\) labeled atoms with known attack geometry, independently of an i.i.d. validation sample of size \(n\). This includes choosing \(F\) from separate training data. Give each atom in \(F\) weight \(\widehat p_i=N_i/n\), using the full validation sample size in the denominator. Let \(\widehat\Delta_F\) be the difference between the fractional and integer optima with these weights. Put \(\widehat\tau=1-\sum_{i\in F}\widehat p_i\). With probability at least \(1-\delta\),
\begin{equation}
 |\RG(P)-\widehat\Delta_F|\le \widehat\tau+
 \sqrt{\frac{2\big((m+1)\log 2+\log(1/\delta)\big)}{n}} .
 \label{ext:fixed}
\end{equation}
\end{proposition}
\begin{proof}
Condition on \(F\). Write \(d_i=p_i-\widehat p_i\) for \(i\in F\), and \(d_0=\tau-\widehat\tau\) for the tail category. Changing the weights from \(\widehat p_F\) to \(p_F\) changes each of the finite optima by a number between \(-\sum_{i\in F}(-d_i)_+\) and \(\sum_{i\in F}(d_i)_+\), since every feasible coordinate lies in \([0,1]\). Both changes lie in that interval, so their difference has absolute value at most its width, \(\sum_{i\in F}|d_i|\). Combining this with the tail bound gives
\[
 |\RG(P)-\widehat\Delta_F|
 \le\tau+\sum_{i\in F}|d_i|
 \le\widehat\tau+|d_0|+\sum_{i\in F}|d_i|.
\]
For the vector \(d\) of all \(m+1\) category errors, \(\|d\|_1=\max_{\sigma\in\{-1,1\}^{m+1}}\sigma^\top d\). For fixed \(\sigma\), assign each observation the sign of its category. Then \(\sigma^\top d\) is the population mean of these signs minus their sample mean, and all signs lie in \([-1,1]\). The one-sided Hoeffding inequality gives \(\Pr(\sigma^\top d>t\mid F)\le e^{-nt^2/2}\). Applying a union bound over the sign vectors gives the stated error bound conditional on \(F\). Averaging over the independent choice of \(F\) gives the same guarantee.
\end{proof}

\section{Realizing packings with Lipschitz scores and ReLU networks}
\label{ext:regular}
Choose a metric on the feature domain whose Borel sets are the given measurable sets. For a finite family of nonempty compact attack sets \(B_i\), enlarge each set by distance \(h\) within that domain to obtain \(B_i^h=\{u:d(u,B_i)\le h\}\).

\begin{lemma}
\label{ext:thick}
There is an \(h>0\) for which enlarging each \(B_i\) to \(B_i^h\) preserves the conflict hypergraph. Every group of atoms with distinct labels has a common attack point after enlargement exactly when it had one before.
\end{lemma}
\begin{proof}
For a label-simple subfamily \(e\) with empty intersection, \(\inf_u\max_{i\in e}d(u,B_i)>0\). If the infimum were zero, we could choose points \(u_j\) whose distances to all the sets in the group tend to zero. For a fixed \(i_0\in e\), take \(b_j\in B_{i_0}\) with \(d(u_j,b_j)\to0\). Compactness yields a subsequence of \(b_j\), hence of \(u_j\), converging to a point in \(B_{i_0}\). The limit has distance zero to every \(B_i\) in the group. Since each \(B_i\) is closed, the limit would belong to all of them, contradicting their empty intersection. Choose \(h\) strictly below the minimum of these positive numbers over all empty-intersection subfamilies. If there are none, any positive \(h\) works. Each existing intersection survives enlargement.
\end{proof}

\begin{proposition}
\label{ext:ramp}
For a finite family of compact attack sets, a Lipschitz probability kernel attains the optimal randomized accuracy. A deterministic classifier can attain its optimal accuracy by choosing the class with the highest Lipschitz score and breaking ties by the smallest class index. For bounded closed axis-aligned boxes in \(\mathbb R^d\), the scores and the probability kernel have exact finite ReLU network realizations with affine outputs.
\end{proposition}
\begin{proof}
Fix \(h\) from Lemma~\ref{ext:thick}. For a feasible fractional vector \(z\), set
\[
 \phi_i(u)=(1-d(u,B_i)/h)_+,\qquad
 g_c(u)=\max_{i:y_i=c}z_i\phi_i(u)
\]
with empty maximum zero. For each class with \(g_c(u)>0\), choose an atom attaining that maximum. All the enlarged attack sets of the chosen atoms contain \(u\). By Lemma~\ref{ext:thick}, the original attack sets therefore have a common point. The packing constraint on these atoms gives \(\sum_c g_c(u)\le1\), since each ramp is at most one. If no atom is chosen, the sum is zero. Add the residual \(1-\sum_c g_c(u)\) to the first coordinate to obtain \(q\). Every coordinate is Lipschitz because distance to a nonempty set is 1-Lipschitz, and the construction uses finite maxima and sums. On each \(B_i\), the coordinate \(q_{y_i}\) is at least \(z_i\). Starting from an optimal fractional packing therefore gives a kernel with optimal randomized accuracy. For an integral optimizer, \(q_{y_i}=1\) on every selected attack set, so the argmax rule is correct there.

For a box \(B_i=\prod_{j=1}^d[\ell_{ij},u_{ij}]\), use the \(\ell^\infty\) feature metric. The distance from \(x\) to the box is \(\max(0,\max_j(\ell_{ij}-x_j),\max_j(x_j-u_{ij}))\). The identities \(t_+=\operatorname{ReLU}(t)\) and \(\max(a,b)=b+(a-b)_+\) realize each step by affine maps and ReLUs. This network outputs probabilities directly. A softmax layer with finite logits gives each class positive probability when \(K\ge2\). Even for one atom, it cannot assign probability one to the correct class. Such networks can still approach the optimal accuracy arbitrarily closely. To see this, mix the constructed \(q\) with the uniform probability vector using mixing weight \(0<\eta<1\). On \([\eta/K,1]\), approximate the logarithm uniformly by a piecewise-linear function, realizable by ReLUs. As the log approximation error tends to zero, softmax applied to the approximate logits converges uniformly to the smoothed probabilities because softmax is uniformly continuous on any compact box containing these logits. Then let \(\eta\downarrow0\). A uniform coordinate error changes each robust success by at most that error.
\end{proof}

For countably many compact attack sets, solve a finite induced problem using the original weights. The classifier constructed from the prefix has population accuracy at least as high as its prefix objective, since it can also succeed on omitted atoms. The tail bound then places its excess population risk below or equal to the omitted mass. Along an exhaustion, the suprema over Lipschitz kernels and over argmax rules with Lipschitz scores equal the measurable optima. For boxes the corresponding result holds for networks of unrestricted finite size, with a further arbitrarily small approximation error if a randomized output uses softmax. The Lipschitz constant and network size may grow as the prefix grows.

\section{Approximating a distribution by moving features within each class}
\label{ext:spatial}
Use relative closed metric balls \(B_s(x)=\{u\in\X:d(u,x)\le s\}\) on one common feature domain. For a law \(P\), write \(A_J^*(P,s)\) for the optimal robust accuracy at radius \(s\) in rule class \(J\in\{D,R\}\).

\begin{proposition}
\label{ext:coupling}
Suppose we can draw \((X,Y)\sim P\) and \((X',Y')\sim Q\) jointly so that \(Y=Y'\) and \(d(X,X')\le h\) almost surely. Such a joint distribution is called a coupling. If \(r\ge h\), then for \(J\in\{D,R\}\)
\begin{equation}
 A_J^*(P,r+h)\le A_J^*(Q,r)\le A_J^*(P,r-h).
 \label{ext:sandwich}
\end{equation}
The two games use the same class of rules on the same feature domain. The bound applies to the atomic laws considered above. For general laws, assume that each admissible rule's robust success is measurable under the corresponding completed probability measures.
\end{proposition}
\begin{proof}
The triangle inequality gives \(B_{r-h}(X)\subseteq B_r(X')\subseteq B_{r+h}(X)\) almost surely. For a fixed deterministic or randomized rule, the two labels agree. Taking the worst success probability over a larger ball can only decrease it. Averaging under the coupling and then taking the supremum over the common rule class gives the two accuracy bounds. To check measurability for general laws on a Polish metric space, take a Borel rule with score \(s_y(u)\). The event \(\inf_{u\in B_t(x)}s_y(u)<a\) consists of the pairs \((x,y)\) for which some \(u\) satisfies both \(d(u,x)\le t\) and \(s_y(u)<a\). It is therefore the projection of a Borel set of triples. This projection is analytic and hence universally measurable. In the deterministic case use the indicator of a correct prediction as the score.
\end{proof}

Suppose \(Q\) is an atomic approximation to \(P\) on a finite or countable set of representative points, with a coupling that preserves labels and moves features by at most \(h\) almost surely. Interchanging \(P\) and \(Q\) in \eqref{ext:sandwich} then bounds the population accuracies by packing values for \(Q\) at radii \(r-h\) and \(r+h\). Subtracting the deterministic upper bound from the randomized lower bound gives the first inequality below. Subtracting the deterministic lower bound from the randomized upper bound gives the second
\begin{gather*}
 A_R^*(Q,r+h)-A_D^*(Q,r-h)\le\RG(P,r),\\
 \RG(P,r)\le A_R^*(Q,r-h)-A_D^*(Q,r+h).
\end{gather*}
Fix \(P\) and a radius \(r>0\) at which both optimal accuracies for \(P\) are continuous as functions of radius. As \(h\downarrow0\), the optimal accuracies and the gap for the approximating laws at \(r\) converge to those for \(P\) at \(r\). Each accuracy is nonincreasing in radius. At a discontinuity the approximation can fail. For example, two equally weighted atoms with different labels at \(-1,1\) on the real line have optimal accuracy \(1/2\) at radius one because both balls contain zero. Moving them to \(-(1+h),1+h\) makes the radius-one balls disjoint and both accuracies become one for every \(h>0\).

\section{Computational Experiments}
\label{apexp:sec:experiments}

\subsection{Instance construction and numerical conventions}
To generate a shared attack point, we choose at least two classes and one vertex from each. We add that point to the attack set of every selected vertex. Vertex $i$ also has a private attack point $s_i$. The selected vertices form a witness row. These rows may contain one another. The hypergraph edges are all singletons and all nonempty subsets of the witness rows. We solve the packing programs using the shared rows and the bounds $0\le z_i\le1$. To compare this smaller program with the full hypergraph, we add every nonempty subedge and the singleton for every vertex, including those with only a private attack point.

We used HiGHS through SciPy to solve the linear program (LP) for fractional packing and the integer program (IP) for integral packing. For the integer solver we set a 120-second time limit and a relative optimality tolerance of zero. We recorded both objective values, solve times, the integer solver’s diagnostics, and the largest violation of an LP constraint or coordinate bound. Numerical results use double-precision floating point (binary64). We certify a positive gap when an exactly feasible fractional point scores above a verified upper bound on the integer optimum. To certify both optima, we compute the integer optimum separately and verify that a feasible rational solution and a rational dual bound give the same value.

\subsection{E1: complete and partial five-cycle prefixes}
\begin{figure}[t]
\centering\includegraphics[width=\columnwidth]{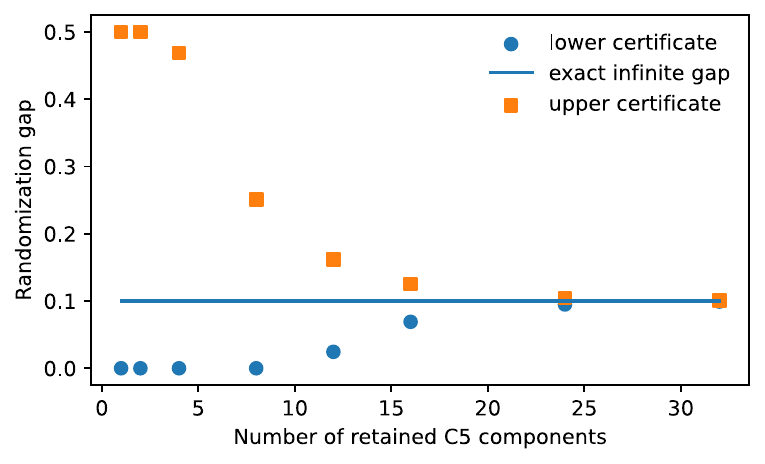}
\caption{Lower and upper bounds on the population gap at the tested complete-cycle prefixes for $\beta=4/5$, using the class-independent upper bound $1/2$.}\label{apexp:fig:c5}
\end{figure}

We tested geometric decay rates $\beta=1/2,4/5,19/20$. At each rate we retained $M=1,2,4,8,12,16$ complete cycles. For $\beta=4/5,19/20$ we also tested $M=24,32$. We solved both packing programs for each of the 22 cases. Using the upper bound $1/2$, which applies to any number of classes, gives a lower bound $L_M$ and an upper bound $U_M$ on the population gap
\[
\begin{aligned}
 L_M &= \max\{0,(1-\beta^M)/10-\beta^M\},\\
 U_M &= \min\{1/2,(1-\beta^M)/10+\beta^M\}.
\end{aligned}
\]
For this three-label example the cap $b_3=1/6$ gives the sharper upper endpoint $\min\{1/6,U_M\}$. We computed both endpoints in rational arithmetic. All 22 intervals contain the population gap $1/10$. Figure~\ref{apexp:fig:c5} shows the eight prefix sizes tested at $\beta=4/5$.

Both comparisons gave their largest absolute error at $\beta=4/5,M=32$. The computed gap differed by $3.0531133\times10^{-16}$ from the formula evaluated in double precision and by $3.0863540\times10^{-16}$ from the exact fraction $(1-(4/5)^{32})/10$. We used exact arithmetic to compute the endpoints for the figure.

If the prefix contains $M$ whole cycles and $k\in\{0,1,2,3,4\}$ vertices of the next cycle, the retained part of the next cycle is bipartite and contributes zero to the gap. The error is still $\beta^M/10$, but the omitted mass is $\beta^M[1-k(1-\beta)/5]$. For $k=0$ the error is exactly one tenth of the omitted mass. For $\beta=1/2,M=0,k=4$ the ratio is $1/6$.

\subsection{E2 and E3: a sharp tail example and binary collapse}
In the six-vertex example, enumeration gives an integer optimum of $4/11$ on the prefix and $5/11$ on all six vertices. Matching rational fractional solutions and dual bounds give $5/11$ in both cases. Adding the last vertex therefore decreases the gap by exactly its mass, $1/11$. The numerical ratio of the absolute decrease to that mass was approximately $1+8.88\times10^{-16}$.

For each of $n=24,48,96$ we generated 12 balanced bipartite graphs at each cross-part edge probability $0.05,0.2,0.5$. For each graph we drew positive weights from an exponential distribution and scaled them to sum to one. Across all 108 runs the largest absolute difference between the numerical fractional and integer optima was $3.33\times10^{-16}$. To check the results, we wrote the stored weights as exact fractions with a common denominator. Using the integer numerators as vertex weights, a minimum-cut computation gives a minimum-weight vertex cover. The remaining vertices form a maximum-weight independent set. Both numerical objectives agreed with the resulting exact optimum to within $3.68\times10^{-16}$. Per-run and per-configuration timings are in the CSV files.
\begin{figure}[t]
\centering\includegraphics[width=\columnwidth]{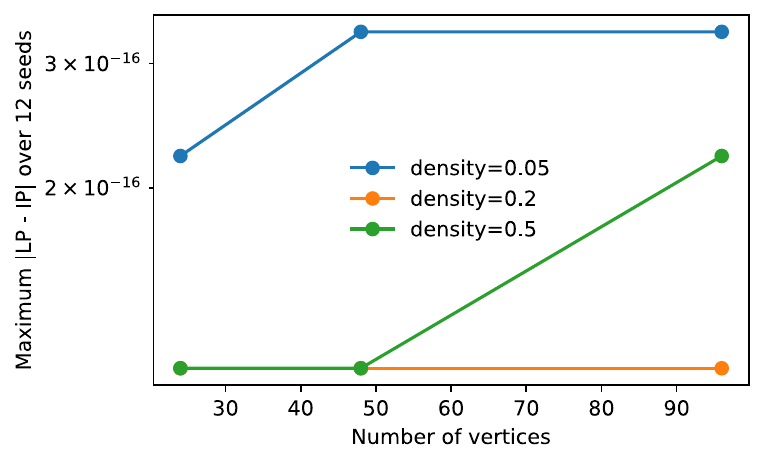}
\caption{Largest absolute difference between the numerical fractional and integer optima over 12 seeds per binary configuration. The exact difference is zero.}\label{apexp:fig:binary}
\end{figure}

\subsection{E4 and E5: changing the game or its constraints}
In the example with three equally weighted atoms of distinct labels at a shared attack point, the pairwise constraints allow $(1/2,1/2,1/2)$. Adding the constraint for all three atoms reduces the fractional optimum from $1/2$ to $1/3$. On the uniform five-cycle, we enumerate all deterministic labelings of the five attack points. When the attacker sees the seed, any random choice of classifier gives a weighted average of these accuracies, so the best deterministic labeling is optimal. When the seed is hidden, we optimize the class probabilities at the five attack points directly.

For the domain example, we intersect the two closed radius-one intervals centered at $-1,+1$ with the allowed input space $\{-1,+1\}$, then check whether they overlap. For the prefix example it starts with the maximal edge $\{1,2,3\}$, intersects it with $\{1,2\}$, and compares the result with discarding every edge that extends beyond the prefix. Table~\ref{apexp:tab:ablations} gives the resulting weighted accuracies.
\begin{table}[t]
\centering\small
\begin{tabular}{@{}lrr@{}}
\toprule
Program or game & Deterministic & Randomized\\
\midrule
Common witness, pairs only & $1/3$ & $1/2$\\
Common witness, triple included & $1/3$ & $1/3$\\
Uniform $C_5$, hidden seed & $2/5$ & $1/2$\\
Uniform $C_5$, visible seed & $2/5$ & $2/5$\\
Relative domain & $1$ & $1$\\
Ambient domain & $1/2$ & $1/2$\\
Intersect edge with prefix & $1/3$ & $1/3$\\
Discard edge & $2/3$ & $2/3$\\
\bottomrule
\end{tabular}
\caption{Optimal accuracies under each choice of game or constraints. In the last two rows, both retained atoms keep their original weight $1/3$.}\label{apexp:tab:ablations}
\end{table}

\subsection{E6: exact rational margins}
We generated 40 instances with three classes and 12 vertices, and 40 with four classes and 16 vertices. Each class had four vertices. We sampled 24 shared attack points for each three-class instance and 32 for each four-class instance, then removed duplicate witness rows. We sampled each integer weight independently from $1$ through $9$ and divided it by the exact sum of the weights. To get a feasible fractional solution, we clip each numerical coordinate to $[0,1]$ and approximate it by a fraction with denominator at most $10^6$. We divide all coordinates by the largest of one, the largest coordinate, and the largest sum over an edge. We compare the resulting score with the exact integer optimum, computed by recursively including or excluding each vertex. The divisor was one in all 80 cases. A separate test uses the edge $\{1,2\}$ and the candidate $(3/5,3/5)$. Its coordinates sum to $6/5$, so rescaling gives $(1/2,1/2)$.

An independent check enumerates feasible vertex subsets to find the integer optimum. For the fractional optimum it verifies a feasible rational solution and a matching rational dual bound. This also determines the exact gap when the first calculation gives a lower bound of zero. Eight three-class runs had positive gaps ranging from $2/219$ to $5/108$. In the four-class group, 18 gaps were positive, ranging from $1/455$ to $7/152$. Every other run had gap zero. Adding all subedges and singletons changed the numerical fractional objective by less than $1.06\times10^{-15}$ and the numerical integer objective by less than $1.12\times10^{-16}$ in every run.

For the largest margin (three classes, seed index 38), the unnormalized weights in vertex order are $(6,6,4,2,7,7,9,1,2,5,3,2)$ and the verified fractional point is
\[
 (1/2,1/2,1/2,1/2,1,1/2,1/2,0,0,1/2,0,1/2).
\]
The fifth vertex has only a private witness. Counting that vertex as a singleton gives 48 edges in the full hypergraph. The displayed point gives $55/108$ and the integer optimum is $25/54$, a difference of $5/108$. The data file lists the coordinates of every verified fractional solution in vertex order.
\begin{figure}[t]
\centering\includegraphics[width=\columnwidth]{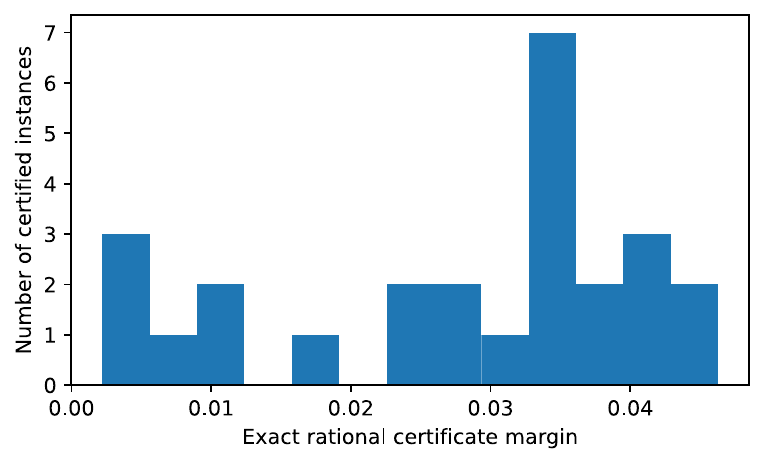}
\caption{Positive lower bounds on the gap in 26 of the 80 instances with rational weights.}\label{apexp:fig:rational}
\end{figure}

\subsection{E7: random multiclass programs}
For each larger graph configuration, we used 25 fixed random seeds and drew exponential weights that we scaled to sum to one. Table~\ref{apexp:tab:multiclass} summarizes gaps across the 25 seeds. The sample variance uses denominator 24. We counted a numerical gap as positive when it exceeded $10^{-8}$. We independently checked each stored weight at its exact binary value, enumerated independent sets, and verified the fractional optimum with a rational solution and a matching dual bound. Exactly 29 of the 100 instances had positive gaps. The smallest positive gap was about $5.98\times10^{-4}$. Dividing every stored weight by their exact sum rescales the gap by a positive factor and preserves its sign. Five of the sampled conflict graphs had more than one connected component.
\begin{table}[t]
\centering\small
\begin{tabular}{rrrrrr}
\toprule
$K$ & $n$ & Pos./25 & Mean & SD & Maximum\\
\midrule
3&18&7&0.004919&0.012309&0.054399\\
3&24&6&0.003374&0.008613&0.038125\\
4&20&6&0.004541&0.011314&0.045120\\
4&28&10&0.007005&0.011631&0.035576\\
\bottomrule
\end{tabular}
\caption{Randomization gaps in the four multiclass configurations. The median exact gap is zero in each group of 25 instances.}\label{apexp:tab:multiclass}
\end{table}
\begin{figure}[t]
\centering\includegraphics[width=\columnwidth]{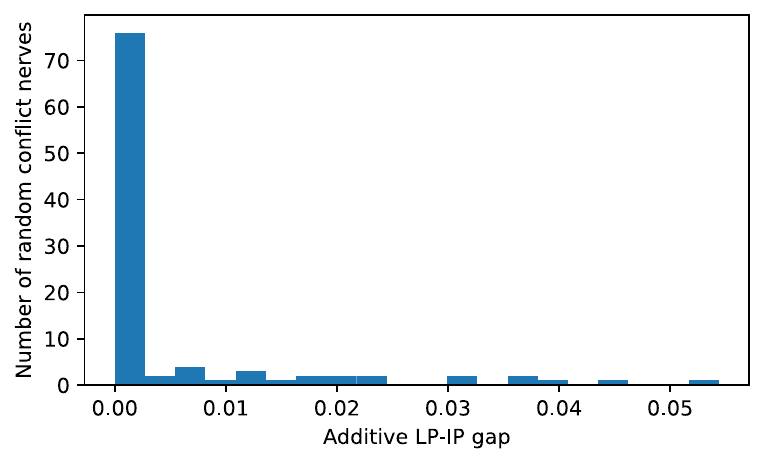}
\caption{Numerical differences between the fractional and integer optima in the 100 multiclass instances.}\label{apexp:fig:multiclass}
\end{figure}

We compared the integer solver’s floating-point dual bound with the exact integer optimum for the stored weights. In 55 of the 100 cases the solver reported a value below that optimum, with a largest shortfall below $6.08\times10^{-17}$. We therefore used verified upper bounds for the gap certificates. In the 80 rational-weight comparisons, evaluating the numerical fractional solutions in exact arithmetic gave a largest constraint violation of $47/2^{52}$, about $1.04\times10^{-14}$. We checked the feasibility of the repaired rational solutions separately.

\subsection{E8: direct comparison with the original game}
In each of the 750 random games, every atom has its own clean input and a nonempty attack set drawn from a separate pool of attack points. Only predictions on those attack points enter the accuracy calculation. We enumerate deterministic classifiers on the attack points. For randomized classifiers we optimize the predicted class probabilities $q_{u,c}$ and each atom’s guaranteed success $t_i$, subject to $t_i\le q_{u,y_i}$ for every $u\in B_i$. Separately, we build the packing problems by listing the sets of distinctly labeled atoms that share an attack point. The direct and packing values differed by at most $2.23\times10^{-16}$ for deterministic classifiers and $1.12\times10^{-16}$ for randomized classifiers. All 750 cases had exactly zero gap. Two runs with one label returned the next representable number above one. Their exact accuracy is one.

We also tested the direct comparison on every assignment of nonempty attack sets drawn from three attack points, using equal-weight atoms. With three distinctly labeled atoms, 337 of the $7^3=343$ ordered assignments gave zero gap and six gave gap $1/6$. In each positive case the three atoms use the three two-element attack sets in different orders. With labels $(1,1,2,3)$, all $7^4=2401$ choices gave zero gap. For each choice, we enumerated deterministic labelings. For both the program over class probabilities and the fractional packing program, we checked that a rational solution and a rational dual bound gave the same value. The two formulations agreed in all 2,744 cases.

\subsection{Wine: the full dataset and a selected five-cycle}
The Wine dataset has 178 chemical profiles, 13 measured features, and three labels \citep{wine1991}. We read the decimal entries in the scikit-learn dataset as exact fractions. For each feature, we subtract its minimum and divide by its range, using all 178 rows. An attacker can move each normalized profile anywhere in the closed $\ell_\infty$ ball of radius $r=1/5$ around it in $\mathbb R^{13}$. All empirical rows have weight $1/178$. Such balls are products of intervals. A finite collection of these boxes shares a point exactly when every pair overlaps. The edges are therefore the singletons, the differently labeled pairs at distance at most $2r$, and the three-label triangles formed by these pairs.

The full hypergraph has 178 singletons, 579 pairs and 8 triples. We found an integer packing of 119 vertices. Taking 57 singletons, 60 pairs and two triples, each with coefficient one, gives a cover of total weight 119 before normalization. The checker verifies that no edge contains two selected vertices and that every vertex is covered. The packing and cover give matching bounds, so the optimal deterministic and randomized accuracies are both $119/178$. The archive includes the raw data, the selected vertices, and every edge in the cover.

We searched the same data for an induced five-cycle in a fixed vertex order. We required the distances for conflict pairs and differently labeled nonedges to fall on opposite sides of $2r$, and reduced the required margin on a fixed grid until we found a cycle. The selected zero-based row indices in cyclic order are $(27,74,38,101,141)$ and their labels are $(0,1,0,1,2)$. The largest distance between neighbors on the cycle is $505/1402$. The smallest distance between nonadjacent rows with different labels is $107/237$. Giving the five selected rows equal weight yields deterministic accuracy $2/5$ and randomized accuracy $1/2$, a gap of $1/10$ on this subpopulation.

The same accuracies hold when we keep each row’s label fixed and spread its mass $1/5$ uniformly over a cube of radius $\delta$ centered on that row, for either $\delta=0.001$ or $0.003$. For two adjacent cubes, the midpoint between their centers is reachable from every input in either cube, since $505/(2\cdot1402)+\delta<r$. The mean robust success probabilities on these two cubes therefore sum to at most one. A deterministic rule can robustly classify an input from at most one of the two cubes. For nonadjacent rows with different labels, the cubes of radius $r+\delta$ are disjoint because $107/237>2(r+\delta)$. A deterministic classifier can therefore protect two nonadjacent cubes by assigning each cube’s label throughout its expanded attack region. At each point, give probability $1/2$ to each distinct label whose expanded cube contains that point. A third distinct label would require a triangle of cycle vertices. Assign any remaining probability to a fixed class. These measurable classifiers attain $2/5$ and $1/2$ for the continuous distributions as well.

\subsection{Reproduction}
The archive includes the scripts, random seeds, hardware and software details, source data, and the solutions used to certify the reported values. Run \texttt{run\_experiments.py} to generate the numerical results and \texttt{independent\_crosscheck.py} to check them independently. Use \texttt{verify\_certificates.py}, \texttt{verify\_stress.py}, and \texttt{verify\_small\_games.py} to repeat the exact comparisons. Run \texttt{wine\_check.py} for the full Wine dataset and the selected five rows. The archive includes the data and their attribution for offline use.

\section{Validation on variable-length records}
\label{append:stat_sim}
The deletion task in the introduction has a known population gap and infinitely many possible contexts. We varied how quickly probabilities decrease with the context index by assigning context \(m\) probability \((1-\beta)\beta^{m-1}\) for \(m\ge1\), with the three labels equally likely in each context. Both values of \(\beta\) therefore give the same population gap, \(1/6\). The empirical calculation includes all observed contexts, even those represented by only one class.

Write \(N_{mc}\) for the count of label \(c\) in context \(m\) and \(N_m=\sum_c N_{mc}\). An optimal deterministic classifier protects a class with the highest count in that context. The fractional program has just one vertex with noninteger coordinates, \((1/2,1/2,1/2)\). If one coordinate is zero, the remaining feasible region is a triangle with integer vertices. If all three coordinates are positive at a vertex, all three pair inequalities must hold with equality. Unobserved classes have weight zero in this calculation. Summing the gains over contexts gives the empirical gap
\[
 \widehat\Delta_n=\frac1n\sum_m
 \max\{0,N_m/2-\max_c N_{mc}\}.
\]
The counts thus determine the empirical gap directly. For a prefix chosen in advance that contains all three labels in the first \(M\) contexts, we sum only the terms with \(m\le M\) and still divide by the full sample size \(n\).

We evaluated two confidence bounds, both at the 0.95 level. For the bound based on the full sample, we ran 100 independent trials for each combination of \(\beta\in\{0.5,0.9\}\) and sample size in Table~\ref{tab:deletion-validation}. All 800 intervals contained the population gap \(1/6\). At \(n=100{,}000\), all 200 lower bounds were positive. At every tested sample size, the mean absolute error was larger for \(\beta=0.9\), where the slower decay spreads probability across more rare contexts.
\begin{table}[t]
\centering\small
\begin{tabular}{rrr}
\toprule
Sample size & \(\beta=0.5\) & \(\beta=0.9\)\\
\midrule
100 & 0.08977 & 0.14037\\
1,000 & 0.03409 & 0.07816\\
10,000 & 0.01090 & 0.02833\\
100,000 & 0.00366 & 0.00946\\
\bottomrule
\end{tabular}
\caption{Mean absolute error of the empirical deletion gap over 100 trials per cell. We measured error against the exact population gap \(1/6\).}
\label{tab:deletion-validation}
\end{table}

For the fixed-prefix bound, we drew 200 independent validation samples for each combination of \(\beta\in\{0.5,0.9\}\), \(M\in\{1,3,6\}\) and \(n\in\{500,2000,10000\}\). We estimated the omitted mass from each validation sample. The intervals from Proposition~\ref{ext:validation} contained the true gap in all 3,600 trials, and 286 had a positive lower endpoint. The concentration inequality guarantees at least 0.95 coverage for each prespecified setting. The file \texttt{deletion\_validation.py} reproduces the counts, seeds and floating-point evaluations of the confidence radii.
\subsection{Calculating a certificate from twelve labeled records}
Consider one context in the string-deletion task from the introduction. Suppose the observed payloads are five copies of \(ab\), four of \(ac\), and three of \(bc\), with labels 1, 2 and 3, respectively. Treat these twelve records as the empirical population. Class 1 and class 2 can each produce \(a\), classes 1 and 3 can produce \(b\), and classes 2 and 3 can produce \(c\). With a deterministic prediction at each received input, at most one class can be correct for every allowed deletion. Protecting class 1 gives the highest empirical robust accuracy, \(5/12\).

A randomized classifier can predict either compatible label with probability one half on each single-character payload and the correct label with probability one on every intact payload. The worst-case probability of a correct prediction is then one half for each class. To check optimality without a solver, multiply the constraints for the shared characters \(a,b,c\) by \(1/4,1/6,1/12\), respectively. Adding the three inequalities gives
\[
  \frac{5}{12}z_1+\frac{4}{12}z_2+\frac{3}{12}z_3
  \le \frac14+\frac16+\frac1{12}=\frac12 .
\]
The left side is empirical randomized accuracy when the \(z_i\) are the classwise worst-case probabilities. The classifier attains the bound, so the gain on these records is \(1/2-5/12=1/12\). The count formula above gives the same answer, \((12/2-5)/12\). If the same twelve records instead have counts \((8,3,1)\), the conflict pattern is identical but the gain is zero: protecting class 1 gives \(8/12\), which exceeds \(1/2\) and is already the fractional optimum. Thus both the attack sets and the observed class frequencies matter.

To see the role of omitted inputs, return to the population with equally likely labels in every context and context masses \(2^{-m}\). On the first \(M\) complete contexts, the gap in population units is \((1-2^{-M})/6\). Subtracting the omitted mass \(2^{-M}\) gives a strictly positive lower bound precisely when \(2^{-M}<1/7\). Two contexts therefore fall short, while three suffice: the nine labeled strings give \(7/48-1/8=1/48\). This last calculation uses the known population weights. If those weights come from a validation sample, Proposition~\ref{ext:validation} supplies the additional allowance for sampling error.

\end{document}